\documentclass[letterpaper,10pt,conference]{IEEEtran}
\IEEEoverridecommandlockouts

\usepackage{cite}

\usepackage{amsmath,amssymb,amsfonts}
\usepackage{graphicx}
\usepackage{textcomp}

\usepackage[table,xcdraw]{xcolor}
\usepackage{authblk}

\usepackage{enumitem}
\usepackage{hyperref}
\hypersetup{hidelinks}
\usepackage{breqn}
\usepackage{algpseudocode}
\usepackage[linesnumbered,ruled,lined]{algorithm2e}

\usepackage{array}
\usepackage{makecell}
\usepackage{tabularray}

\usepackage{svg}
\usepackage{graphicx}
\usepackage[caption=false,font=footnotesize]{subfig}
\usepackage{multirow}
\usepackage{balance}
\usepackage{placeins}
 \usepackage{enumitem}
 \usepackage{mdframed}

\usepackage{graphicx}
\usepackage{xcolor}
\newcommand{\benchresult}[2]{\(#1{\scriptstyle\,\color{black!55}\pm #2}\)} 
\newcommand{\secondbenchresult}[2]{\(\underline{#1}{\scriptstyle\,\color{black!55}\pm #2}\)}

\providecommand{\benchresult}[2]{$#1 \pm #2$}
\providecommand{\bestbenchresult}[2]{$\mathbf{#1 \pm #2}$}

\graphicspath{%
  {assets/figures/pdf/}%
  {assets/figures/raster/}%
  {assets/figures/vector/}%
}
\svgpath{{assets/figures/vector/}}

\renewcommand\IEEEkeywordsname{Keywords}

\allowdisplaybreaks

\definecolor{revision_color}{rgb}{0.0,0.0,0.0}

\usepackage{balance}
\usepackage{lastpage}

\makeatletter
    \def\balanceissued{unbalanced}
    \let\oldbibitem\bibitem
    \def\bibitem{%
        \ifnum\thepage=\lastpage@lastpage%
            \expandafter\ifx\expandafter\relax\balanceissued\relax\else%
                \balance%
                \gdef\balanceissued{\relax}\fi%
            \else\fi%
        \oldbibitem}

\allowdisplaybreaks
\begin{document}

\title{\LARGE \bfseries Can Policy Structure Compensate for Simplified Training Environments in Autonomous Driving?}

\author{Simon Idoko, Arun Kumar Singh%
  \thanks{All authors are with the University of Tartu, Estonia.
  (e-mail: \url{cisimon7@gmail.com} and \url{arun.singh@ut.ee}).}%
  \thanks{This work was supported in part by the Estonian Research Council under Grant PSG753 and by Project TEM-TA101, which was co-funded by the European Union and the Estonian Research Council.\\
  The LCEM implementation and CARLA benchmark code are available at \url{https://github.com/cisimon7/LCEM-Autonomous-Driving}.}}

\IEEEaftertitletext{%
  \vspace{-0.4\baselineskip}
  \begin{center}
    \includegraphics[width=\textwidth]{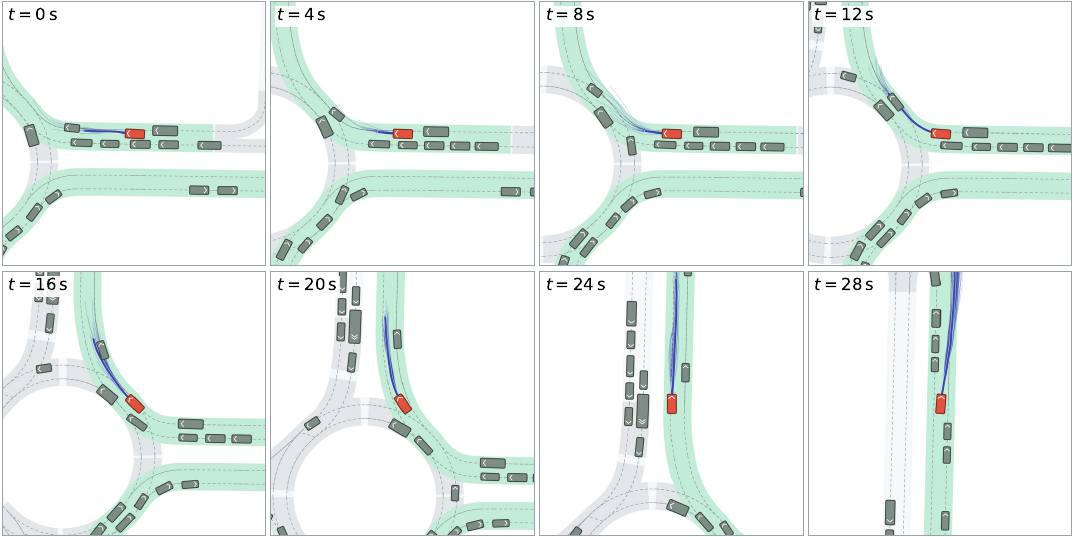}
    \par\vspace{8pt}
    \refstepcounter{figure}\label{fig:teaser-v3}%
    \parbox{\textwidth}{\footnotesize Fig.~\thefigure. Closed-loop LCEM
    driving in CARLA. The ego vehicle (red) follows the selected plan
    (bold blue) among sampled CEM trajectories (thin blue). Other vehicles
    are gray, and the route corridor is green. White arrowheads show vehicle
    travel direction. The eight snapshots span 28~s.}
  \end{center}
  \vspace{0.2\baselineskip}}

\maketitle

\begin{abstract}

\noindent Autonomous driving requires policies that can handle different road layouts, traffic conditions, and the behavior of surrounding vehicles. However, training across these diverse scenarios in an advanced simulator can be computationally expensive. In this work, we investigate whether the policy structure can compensate for simplified training environments and support transfer to more complex driving conditions. We propose a structured, continuous-action driving policy modeled as a learned trajectory optimizer. Specifically, we develop a learned variant of the cross-entropy method (LCEM), trained exclusively in a lightweight simulator containing only straight roads using a combination of Imitation and Reinforcement Learning. Operating on privileged information---specifically instantaneous actor positions, velocities, and lane boundaries---the policy transfers directly to CARLA without fine-tuning. On the standard Longest6 v2 benchmark, the transferred policy achieves a driving score of 61 and 91\% route completion, with results comparable to other evaluated baselines and higher scores than Think2Drive and Roach on both metrics. Moreover, in custom scenarios involving slow-moving traffic and static parked vehicles, our approach substantially outperforms all evaluated baselines. We also discuss several factors that help or prevent the successful transfer from simple training environments to more complex CARLA scenarios. Specifically, we show that route reference waypoints play a key role -- preprocessing the agent's reference lines on Longest6 v2 improves the driving score to 68 and route completion to 98\%, leaving a five-point driving score gap to PDM-Lite and CaRL.

\end{abstract}


\begin{IEEEkeywords}
autonomous driving, trajectory optimization, latent-space planning,
cross-entropy method, imitation learning, reinforcement learning
\end{IEEEkeywords}
\section{Introduction}
\label{sec:introduction}

Autonomous driving policies need to adapt to different road layouts and traffic situations, while following their intended route. This requires adjusting driving speed to match other vehicles, overtaking slower vehicles, and rounding to avoid collisions with stationary vehicles. To learn to handle these situations, a driving policy must be exposed to a variety of scenarios during training. High-fidelity simulators such as CARLA allow the creation of driving scenarios in a controlled environment with different road layouts, traffic participants, and environmental conditions~\cite{dosovitskiy2017carla}. However, collecting large amounts of driving experience in high-fidelity simulators is computationally costly, especially when policies must interact with the environment multiple times during training~\cite{jaeger2025carl}.

Different approaches have shown that strong driving performance can be achieved using supervised learning approaches and representations. For example, PlanT combines imitation learning and efficient object-level representations, whereas CaRL investigates scaling up reinforcement learning with privileged information and simple reward functions~\cite{renz2022plant,jaeger2025carl}. However, these were trained either directly in CARLA or using CARLA-collected data, where they saw different road layouts and traffic-scenario combinations similar to their evaluation cases.

In contrast, some previous studies have also shown that driving policies can learn useful behaviors in one simulator and transfer them to another. Most of them rely on training environments that cover a wide range of driving scenarios, often close to those found in the more complex simulators used for evaluation. For example, GIGAFLOW~\cite{cusumano2025gigaflow} trains policies through large-scale multi-agent self-play and transfers them directly to CARLA, nuPlan, and Waymax~\cite{gulino2023waymax} without further training. The key idea is to expose the policy to different combinations of road layouts and traffic scenarios using a fast, computationally efficient simulator. Other studies have explored using lightweight simulators to reduce training costs. In particular, the approach in~\cite{10588560} first trains a reinforcement learning policy in their simplified environment, SUMO, before transferring it to CARLA for further training under more realistic driving conditions. While this reduces the amount of training needed in CARLA, the policy still requires additional training to adapt better to the new environment.

This leads to the main research question of this work: \textbf{Can policy structure compensate for a simplified training environment in autonomous driving?} We hypothesize that incorporating a planning process into the policy can reduce how much it needs to learn from either collected data or trial and error in the simulator. If the hypothesis holds, a policy trained on simple road layouts may still handle more complex roads and traffic situations, or at least perform close to policies trained using more advanced simulators.

To investigate this, we develop a continuous-action driving policy based on latent-space cross-entropy optimization. Rather than learning the entire planning process, we keep the search procedure fixed and learn the components that guide it, including the latent representation, the plan generator, and the context-dependent cost weights and parameters. We train these components end-to-end using a combination of imitation learning (IL) and reinforcement learning (RL).

We study how well this policy transfers from a lightweight simulator containing only straight roads to CARLA—that is, all data for IL training and interactions for RL fine-tuning are collected exclusively in the lightweight simulator. The training road layout contains no curves, junctions, or other complex geometry, and surrounding traffic is governed by a simple rule-based controller. However, rather than moving only in straight lines, environment vehicles also cross the road at various angles and merge into the straight road. The policy takes privileged scene information as input, including the current positions, headings, and velocities of nearby vehicles, as well as lane boundaries.
Once trained, the policy is evaluated directly in CARLA without any additional fine-tuning. To handle curved roads during CARLA evaluations, we apply Frenet-frame transformations~\cite{9473026,werling2010optimal} to align the planned driving trajectories on straight roads with the actual road curvature. We subsequently use the differential flatness property of the kinematic bicycle model to obtain the CARLA-aligned control sequence from the transferred state trajectory.

\noindent In summary, our main contributions are:
\begin{itemize}[leftmargin=*]
    \item \textbf{A learned latent-space trajectory optimizer.}
    We develop a continuous-action driving policy based on latent-space cross-entropy optimization with learned latent representations, plan generation, and context-dependent cost weights and parameters.

    \item \textbf{An IL--RL training framework using simplified simulation.}
A training pipeline that uses IL to train base networks, followed by learning policy residuals via RL fine-tuning---all in a simplified, highly GPU-parallelizable simulator.

    \item \textbf{Direct transfer to CARLA and analysis of generalization.}
    We evaluate the policy in CARLA without additional in-simulator fine-tuning. On the standard Longest6 v2 benchmark, it achieves a driving score of 61 and 91\% route completion. Its driving score is close to that of PlanT~\cite{renz2022plant}, and its route completion is higher than that of CaRL~\cite{jaeger2025carl}. LCEM outperforms Think2Drive~\cite{li2024think2drive} and Roach~\cite{zhang2021roach} on both metrics. Moreover, we outperform all evaluated baselines across two custom benchmarks designed to explicitly test the policy's capability to generate complex overtaking and lane-change maneuvers.

We further analyze the factors that assist or hinder successful transfer from simplified environments to CARLA. For example, we show that preprocessing the agent's reference lines on Longest6 v2 raises the driving score to 68 and route completion to 98\%, leaving a five-point driving-score gap to PDM-Lite and CaRL in Table~\ref{tab:longest6-results}.

\end{itemize}
\section{Related Work}
\label{sec:related_work}

\subsection{Structured Policies and Learned Trajectory Optimization}
\label{sec:related_structured_policies}

\noindent Optimization-based policies incorporate an explicit planning computation
into the learned decision process~\cite{karkus2023diffstack}. Differentiable MPC learns controller
costs and dynamics through a differentiable optimization
layer~\cite{amos2018differentiable}. Amos and Yarats extend this principle
to sampling-based optimization through the differentiable cross-entropy
method (DCEM)~\cite{amos2020dcem}. Their approach learns a low-dimensional
action-sequence decoder and supports policy-gradient updates to the
decoder and reward model through the embedded optimizer. In autonomous
driving, DIPP jointly trains motion prediction and planning through a
differentiable nonlinear optimizer, including learnable planning-cost
weights, using human driving demonstrations~\cite{huang2023differentiable}. Differentiable optimization-based driving policies have also been combined with generative models for autonomous driving \cite{shrestha2023end}, \cite{idoko2024learning}.

A learned sampling-based optimizer can also be used as a structured navigation policy. For example, Sacks and Boots learn a normalizing-flow distribution and
a warm-start model, carrying out sampling-distribution updates in latent
space while optimizing prescribed task costs~\cite{sacks2023sampling}.
FlowPlan learns a scene-conditioned sampling distribution over a latent
space of driving trajectories~\cite{agarwal2022flowplan}. Its trajectory
autoencoder is pretrained on human demonstrations and held fixed during
sampling-model training, while a prescribed planning objective provides
the training signal. FlowPlan also examines CEM refinement of the
generated candidates. These methods establish the relevance of learned
trajectory representations and sampling distributions to planning~\cite{idoko2026flowopt}.

\textit{Our work builds upon differentiable CEM~\cite{amos2020dcem} and uses soft cost weights to refit the latent sampling distribution. Our driving policy combines learned latent representations, candidate generation, and context-dependent cost weights and parameters within a fixed CEM search, using IL and RL in a simplified driving simulator.}


\subsection{IL and RL  for Autonomous Driving}
\label{sec:related_il_rl}

\noindent We focus on approaches that use privileged information such as lane boundaries, route information, and the current state of neighboring agents.  PlanT \cite{renz2022plant} uses a transformer to predict waypoints from object-level inputs, trained with a privileged rule-based expert in CARLA. CaRL \cite{jaeger2025carl} learns privileged policies using PPO, with a reward centered on route completion, collecting training experience in CARLA. Think2Drive \cite{li2024think2drive} learns a latent world model from CARLA experience, and trains its driving policy on imagined rollouts. Roach \cite{zhang2021roach} learns a privileged RL coach that is then used to train a camera-based imitation policy. GRI \cite{chekroun2023gri} learns from a combination of demonstration transitions and online exploration in a shared replay buffer, assigning demonstrations a high reward, and using an off-policy RL objective to process both types of experience. The CARLA autopilot generates the driving demonstrations for GRI. Lu et al. \cite{lu2023imitation} combine behavioral cloning with soft actor-critic~\cite{haarnoja2018sac}, using human driving demonstrations and simple safety rewards to improve robustness in challenging driving scenarios.

\textit{We extend hybrid IL--RL training to the internal components of a structured trajectory optimizer. Our approach treats the RL part as learning a residual correction over the IL policy~\cite{alakuijala2020residual}, providing a natural way to fuse both learning mechanisms. Moreover, while the above-cited works train directly in the deployment environment, we generate all demonstrations and RL experience in a lightweight simulator that can be massively parallelized across GPUs to enable scalable RL. Finally, our demonstrations come from a simple rule-based approach, and thus our training pipeline does not use any real-world driving logs. We evaluate the resulting policy directly in CARLA without fine-tuning, enabling us to investigate whether simplified simulation and supervision are sufficient for policy transfer.}

\subsection{Cross-Simulator Transfer for Autonomous Driving}
\label{sec:related_transfer}
\noindent Cross-simulator transfer explores whether driving skills learned in a simple, fast simulator remain effective when deployed in a more realistic one. For example, Gutiérrez-Moreno et al.~\cite{10588560} first train a reinforcement learning policy in the lightweight SUMO traffic simulator~\cite{lopez2018sumo} before transferring it to CARLA for additional training under more realistic conditions. While this two-stage approach reduces the time spent training in CARLA, the policy still requires fine-tuning to adapt to the new environment. In contrast, our work investigates whether a structured policy trained entirely on straight roads in a lightweight simulator can transfer directly to CARLA without any fine-tuning.

At a much larger scale, GIGAFLOW~\cite{cusumano2025gigaflow} trains policies through multi-agent self-play in a fast simulator and transfers them directly to CARLA, nuPlan, and Waymax. Crucially, however, GIGAFLOW's training simulator still replicates complex urban road networks, including 128 map variants derived from eight CARLA towns. Operating with discrete low-level jerk actions and evaluated on the original Longest6 benchmark, GIGAFLOW demonstrates that direct transfer is possible when the fast training simulator preserves rich road geometries and diverse traffic interactions.

Even when training and testing within CARLA itself, policies can struggle to generalize to minor changes in the driving scene. For instance, PlanT 2.0~\cite{gerstenecker2025plant2} shows that learned policies often overfit to rigid expert demonstrations and struggle when obstacle diversity is limited. These findings suggest that road geometry and traffic interactions play distinct roles during training\textemdash raising the question of whether we can separate the two, exposing the policy to diverse vehicle interactions while keeping the road layout simple.

\textit{Our work explores this exact question by training a continuous-action, structured driving policy exclusively on straight roads. Unlike GIGAFLOW, which relies on diverse urban maps during training, we strip away complex road geometry and rely on a learned trajectory optimizer to handle curves and intersections at test time. Moreover, our driving policy produces continuous action commands in contrast to the discrete action choices produced by  GIGAFLOW. Finally, rather than evaluating only on short, isolated maneuvers, we test our policy on sustained, long-horizon urban driving via the standard Longest6 v2 benchmark without fine-tuning on CARLA. Finally, by evaluating on custom scenarios with slow-moving traffic and parked vehicles, we highlight both the capabilities that transfer seamlessly from simple environments and the conditions that limit generalization.}

\begin{figure*}[!t]
  \centering
  \includegraphics[width=\textwidth]{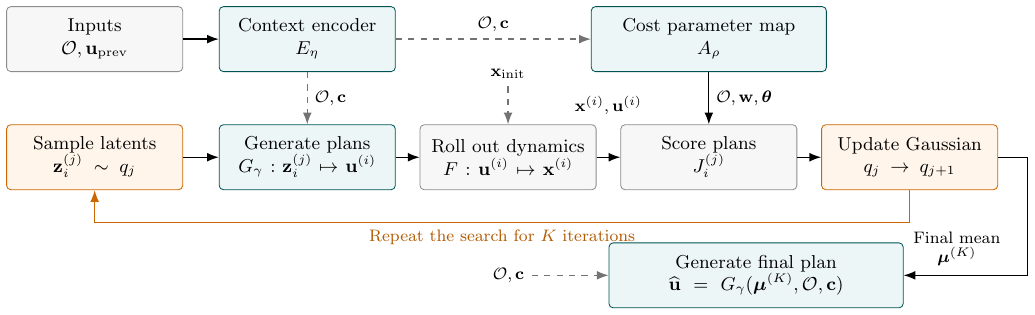}
  \caption{Latent-space CEM for one planning decision. The context encoder
  and cost map run once. Candidate rollout costs guide the Gaussian update
  at each iteration. The same generator produces candidate controls during
  the search and maps the final latent mean to the output plan. Teal boxes
  denote learned maps and orange boxes denote sampling and distribution updates.}
  \label{fig:latent-cem-v3}
\end{figure*}

\begin{figure*}[!t]
  \centering
  \includegraphics[width=\textwidth]{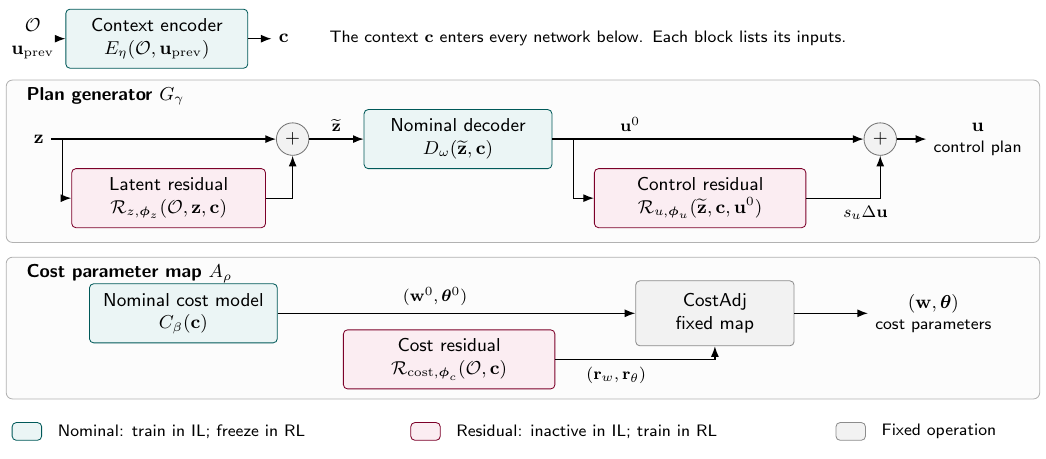}
  \caption{Network components of the planning policy. The upper branch
  generates control sequences from latent samples, and the lower branch
  computes the weights and parameters used to score them. Both branches
  use the scene context. Teal networks are trained with IL and frozen
  during RL. Purple residual networks are trained with RL.}
  \label{fig:network-components-v3}
\end{figure*}

\section{Method}
\label{sec:method-v3}

\subsubsection*{Symbols and Notations} Scalars are written in italics, vectors in bold lowercase, and matrices in bold uppercase letters. The cost vector $\mathbf C$ is an exception. Learned and fixed maps are written in upper-case italic letters, with a subscript for their trainable parameters (e.g., $E_\eta$). Subscript $k$ indexes time steps along the planning horizon, and superscript $(j)$ indexes CEM iterations.

\subsection{Structured Planning Policy}
\label{sec:struct_policy}
\noindent Our closed-loop driving policy involves solving the following trajectory optimization problem in a receding-horizon manner:
\begin{subequations}\label{eq:planning-v3}
\begin{align}
\min_{\mathbf{x},\mathbf{u}} \quad & J(\mathbf{x},\mathbf{u};\mathcal{O},\mathbf{w},\boldsymbol{\theta}) = \mathbf{w}^\top \mathbf{C}(\mathbf{x},\mathbf{u};\mathcal{O},\boldsymbol{\theta}), \label{eq:objective-v3} \\
\mathrm{s.t.} \quad & \mathbf{x}_0 = \mathbf{x}_{\mathrm{init}}, \quad \mathbf{x}_{k+1} = \mathbf{f}(\mathbf{x}_k,\mathbf{u}_k), \quad \mathbf{u}_k \in [-\mathbf{b},\mathbf{b}], \label{eq:constraints-v3}
\end{align}
\end{subequations}
\noindent where the observation $\mathcal{O}$ contains the ego state, road boundaries, and nearby actor states. The state at time step $k$ is $\mathbf{x}_k=(x_k,y_k,\psi_k,v_k)^\top$, which consists of the longitudinal and lateral positions, heading, and forward speed, respectively. The control input at time step $k$ is $\mathbf{u}_k=(a_k,\delta_k)^\top$, consisting of the acceleration and steering commands. We stack $\mathbf x_1,\ldots,\mathbf x_H$ and $\mathbf u_0,\ldots,\mathbf u_{H-1}$ into $\mathbf x\in\mathbb R^{4H}$ and $\mathbf u\in\mathbb R^{2H}$, respectively. The planning objective \eqref{eq:objective-v3} is a weighted sum of individual cost terms, stacked in $\mathbf{C}$ (with weights $\mathbf{w}$), including penalties on road-boundary violation, predicted obstacle overlap, control magnitude, control variation, target-speed error, corridor-center error, and speed-limit violation, as well as a term that encourages route progress. The vector $\boldsymbol{\theta}$ defines the obstacle margin, lane margin, barrier softness, and target speed, which parameterize several of these cost terms. We use a standard bicycle kinematics model to define $\mathbf{f}$. The interval in \eqref{eq:constraints-v3} is componentwise, with effective bound
$\mathbf b=\mathbf b^{\mathrm{dec}}+s_u\mathbf b^{\mathrm{res}}$.
Here $\mathbf b^{\mathrm{dec}}$ and $\mathbf b^{\mathrm{res}}$ are the componentwise
magnitude limits of the nominal decoder output and the unscaled control residual, respectively.

\subsection{Latent-Space CEM Solver}
\label{sec:latent-cem-v3}
\noindent To solve \eqref{eq:objective-v3}-\eqref{eq:constraints-v3}, we use a differentiable variant of the cross-entropy method \cite{cem} equipped with several learnable modules which are trained using a combination of IL and RL. We explain the training process in later sections, but here we describe the solution process assuming the following learned models are in place.

\begin{itemize}[leftmargin=*]
    \item An encoder $E_\eta$ which generates a context vector $\mathbf{c}\in\mathbb R^{d_c}$ using current observations and the control input $\mathbf u_{\mathrm{prev}}$ computed at the previous planning step: $\mathbf c=E_\eta(\mathcal O,\mathbf u_{\mathrm{prev}})$
    \item A plan generator $G_\gamma$ that maps a latent vector $\mathbf z\in\mathbb R^{d_z}$, with $d_z<2H$, to a complete control sequence: $\mathbf u(\mathbf z)=G_\gamma(\mathbf z,\mathcal O,\mathbf c)$. As shown in Fig.~\ref{fig:network-components-v3}, it consists of three different learned maps \textemdash a trajectory decoder $D_{\omega}$, and two residual blocks $\mathcal R_{z,\boldsymbol\phi_z}$ and $\mathcal{R}_{u,\boldsymbol\phi_u}$. Thus, $\gamma=(\omega,\boldsymbol\phi_z,\boldsymbol\phi_u)$. 
    \item A cost parameter map that produces the cost weights and parameters: $(\mathbf w,\boldsymbol\theta)=A_\rho(\mathcal O,\mathbf c)$. The $A_\rho$ is again divided into a nominal cost model $C_{\beta}$ and a residual block $\mathcal{R}_{\mathrm{cost},\boldsymbol\phi_c}$, so $\rho=(\beta,\boldsymbol\phi_c)$.
\end{itemize}

\begin{algorithm}[t]
\caption{Learned latent-space CEM planning}
\label{alg:latent-cem-v3}
\KwIn{$\mathcal O,\mathbf x_{\mathrm{init}},\mathbf u_{\mathrm{prev}}$;
learned maps $E_\eta,G_\gamma,A_\rho$; solver settings}
\KwOut{Planned control sequence $\widehat{\mathbf u}$}

$\mathbf c\gets E_\eta(\mathcal O,\mathbf u_{\mathrm{prev}})$\;
$(\mathbf w,\boldsymbol\theta)\gets A_\rho(\mathcal O,\mathbf c)$\;
$\boldsymbol\mu^{(0)}\gets\mathbf0$;
$\boldsymbol\sigma^{(0)}\gets\sigma_{\mathrm{init}}\mathbf1$\;

\For{$j=0,\ldots,K-1$}{
  \For{$i=1,\ldots,N$}{
    Sample $\mathbf z_i$ using Eq.~\eqref{eq:latent-sampling-v3}\;
    $\mathbf u_i\gets G_\gamma(\mathbf z_i,\mathcal O,\mathbf c)$\;
    $\mathbf x_i\gets F(\mathbf x_{\mathrm{init}},\mathbf u_i)$\;
    $J_i\gets J(\mathbf x_i,\mathbf u_i;
      \mathcal O,\mathbf w,\boldsymbol\theta)$\;
  }
  Compute $\alpha_i$, $i=1,\ldots,N$,
    using Eq.~\eqref{eq:soft-weights-v3}\;
  Update $\boldsymbol\mu^{(j+1)},\boldsymbol\sigma^{(j+1)}$
    using Eq.~\eqref{eq:cem-update-v3}\;
}

$\widehat{\mathbf u}\gets G_\gamma(\boldsymbol\mu^{(K)},\mathcal O,\mathbf c)$\;
\Return{$\widehat{\mathbf u}$}\;
\end{algorithm}

\noindent Fig.~\ref{fig:latent-cem-v3} and
Alg.~\ref{alg:latent-cem-v3} show the computation at one planning cycle.
The CEM solver receives the current observation, the initial ego state, and the
previous control input. It performs $K$ search iterations with $N$
candidate plans per iteration.

\noindent\textbf{Context and cost parameters (lines 1--2).} We first obtain the context vector $\mathbf{c}$ by calling the encoder $E_{\eta}$ on the scene observation and the control input computed at the previous planning cycle: $(\mathcal{O},\mathbf{u}_{\mathrm{prev}})$. Subsequently, the cost parameter map $A_\rho$ produces the cost weights and parameters through the following computations (lower branch of Fig.~\ref{fig:network-components-v3}):

\begin{equation}
(\mathbf w^0,\boldsymbol\theta^0) = C_\beta(\mathbf c).
\label{eq:nominal-cost-map-v3}
\end{equation}
\begin{align}
(\mathbf r_w,\mathbf r_\theta)
&=\mathcal R_{\mathrm{cost},\boldsymbol\phi_c}
  (\mathcal O,\mathbf c),\notag\\
(\mathbf w,\boldsymbol\theta)
&=\operatorname{CostAdj}
  (\mathbf w^0,\boldsymbol\theta^0,\mathbf r_w,\mathbf r_\theta).
\label{eq:full-cost-map-v3}
\end{align}

\noindent The fixed map $\operatorname{CostAdj}$ uses the residuals
$(\mathbf r_w,\mathbf r_\theta)$ to adjust the nominal outputs
$(\mathbf w^0,\boldsymbol\theta^0)$ and obtain the cost weights
and parameters $(\mathbf w,\boldsymbol\theta)$.
It has no trainable parameters and keeps the adjusted cost
parameters within their valid bounds.
These outputs are computed once per planning decision and used
to score all candidate plans.

\noindent\textbf{Initial distribution and search loop (lines 3--5).}
At iteration $j$, we define the following sampling distribution 

\begin{equation}
q_j(\mathbf{z})=
\mathcal{N}\!\left(
\boldsymbol{\mu}^{(j)},
\operatorname{diag}\bigl((\boldsymbol{\sigma}^{(j)})^{\odot 2}\bigr)
\right),
\label{eq:latent-distribution-v3}
\end{equation}
where $\boldsymbol{\mu}^{(j)}$ and $\boldsymbol{\sigma}^{(j)}$ contain the
latent mean and standard deviations.
The operator $\odot$ denotes elementwise multiplication, and superscript
$\odot 2$ denotes elementwise squaring.
Line~3 sets $\boldsymbol{\mu}^{(0)}=\mathbf{0}$ and
$\boldsymbol{\sigma}^{(0)}=\sigma_{\mathrm{init}}\mathbf{1}$, with
$\sigma_{\mathrm{init}}>0$.
Thus, each latent coordinate has the same initial spread.
The previous control input affects the search through $\mathbf{c}$.
Lines~4--5 start the search loop and the candidate loop.

\noindent\textbf{Latent sampling and plan generation (lines 6--7).}
We draw latent vector samples as follows.

\begin{equation}
\begin{aligned}
\boldsymbol{\epsilon}_i
&\sim\mathcal{N}(\mathbf{0},\mathbf{I}),\\
\mathbf{z}_i
&=\boldsymbol{\mu}^{(j)}+
\boldsymbol{\sigma}^{(j)}\odot\boldsymbol{\epsilon}_i,
\qquad i=1,\ldots,N.
\end{aligned}
\label{eq:latent-sampling-v3}
\end{equation}
Here, $\mathbf{I}$ is the $d_z\times d_z$ identity matrix.
For brevity, we omit the iteration index $j$ from per-candidate
quantities such as $\mathbf{z}_i$, $\mathbf{u}_i$, and $J_i$.
This is the \emph{Sample latents} block in the figure.
Each latent vector sample is mapped by the \emph{Generate plans} block (Figs.~\ref{fig:latent-cem-v3} and~\ref{fig:network-components-v3}) to a full control sequence through the following computations, where $s_u$ is a constant scaling factor.

\begin{align}
\widetilde{\mathbf z}_i
&=\mathbf z_i+\mathcal R_{z,\boldsymbol\phi_z}
  (\mathcal O,\mathbf z_i,\mathbf c),\notag\\
\mathbf u^0_i
&=D_\omega(\widetilde{\mathbf z}_i,\mathbf c),\notag\\
\Delta\mathbf u_i
&=\mathcal R_{u,\boldsymbol\phi_u}
  (\widetilde{\mathbf z}_i,\mathbf c,\mathbf u^0_i),\notag\\
\mathbf{u}_i
&=\mathbf u^0_i+s_u\Delta\mathbf u_i.
\label{eq:full-generator-v3}
\end{align}

\noindent\textbf{Dynamics rollout and cost evaluation (lines 8--10).}
The \emph{Roll out dynamics} block computes
$\mathbf{x}_i=F(\mathbf{x}_{\mathrm{init}},\mathbf{u}_i)$.
The operation $F$ applies the model $\mathbf{f}$ repeatedly over the horizon:
\begin{equation}
\begin{aligned}
\mathbf{x}_{0, i}&=\mathbf{x}_{\mathrm{init}},\\
\mathbf{x}_{k+1, i}
&=\mathbf{f}(\mathbf{x}_{k, i},\mathbf{u}_{k, i}),
\quad k=0,\ldots,H-1.
\end{aligned}
\label{eq:candidate-rollout-v3}
\end{equation}
All candidate rollouts start from the same ego state.
The \emph{Score plans} block then evaluates each state and control sequence
using \eqref{eq:objective-v3}.
This gives the scalar cost $J_i$ in line~9.
The candidate loop ends after all $N$ plans have been scored.

\noindent\textbf{Soft cost weights (line 11).}
At iteration $j$, the solver converts the costs into normalized weights:
\begin{equation}
\alpha_i =
\frac{\exp(-J_i/\tau_j)}
{\displaystyle\sum_{i'=1}^{N}\exp(-J_{i'}/\tau_j)},
\qquad \tau_j>0.
\label{eq:soft-weights-v3}
\end{equation}
Lower-cost control sequence candidates receive larger weights.
The temperature $\tau_j$ controls how strongly the update favors these
candidates. For $K>1$, we use $\tau_j=\tau_{\mathrm{init}}(\tau_{\mathrm{final}}/\tau_{\mathrm{init}})^{j/(K-1)}$ for $j=0,\ldots,K-1$, with endpoints 10 and 1. For $K=1$, we use $\tau_{\mathrm{final}}$. The weights sum to one.
This soft weighting avoids the discrete elite-selection step typically associated with CEM and is crucial for the end-to-end learning described later.

\noindent\textbf{Gaussian update (lines 12--13).}
The \emph{Update Gaussian} block fits the next distribution to the weighted
latent samples:
\begin{subequations}\label{eq:cem-update-v3}
\begin{align}
\boldsymbol{\mu}^{(j+1)}
&=\sum_{i=1}^{N}\alpha_i\mathbf{z}_i,
\label{eq:cem-mean-v3}\\
\boldsymbol{\sigma}^{(j+1)}
&=\left[
\sum_{i=1}^{N}\alpha_i
\left(\mathbf{z}_i-\boldsymbol{\mu}^{(j+1)}\right)^{\odot 2}
\right]^{\odot 1/2}.
\label{eq:cem-std-v3}
\end{align}
\end{subequations}
The exponent $\odot 1/2$ denotes the elementwise square root.
The variance calculation uses the updated mean
$\boldsymbol{\mu}^{(j+1)}$.
The latent vectors at the next iteration are sampled from this updated Gaussian.

\noindent\textbf{Final plan and execution (lines 14--15).}
After $K$ iterations, we apply the same plan generator as in
\eqref{eq:full-generator-v3} to the final latent mean, including both the
latent and control residuals.

\begin{equation}
\widehat{\mathbf{u}}=
G_{\gamma}(\boldsymbol{\mu}^{(K)},\mathcal O,\mathbf{c}).
\label{eq:final-plan-v3}
\end{equation}
The algorithm returns this control sequence. The policy applies the average of the first few control inputs and repeats the procedure at the
next planning decision with an updated observation.


\subsection{Two-Stage Imitation Learning}
\label{sec:il-v3}

\noindent We use IL to learn the context encoder $E_\eta$, trajectory decoder
$D_\omega$, and the nominal cost model $C_\beta$. We assume access to an expert dataset $\mathcal D$, wherein each sample contains the current observation $\mathcal O$, the initial ego state $\mathbf x_{\mathrm{init}}$, the
previous control input $\mathbf u_{\mathrm{prev}}$, and the expert
state and control sequences $(\mathbf x^\star,\mathbf u^\star)$.

\begin{figure*}[t]
  \centering
  \includegraphics[width=\textwidth]{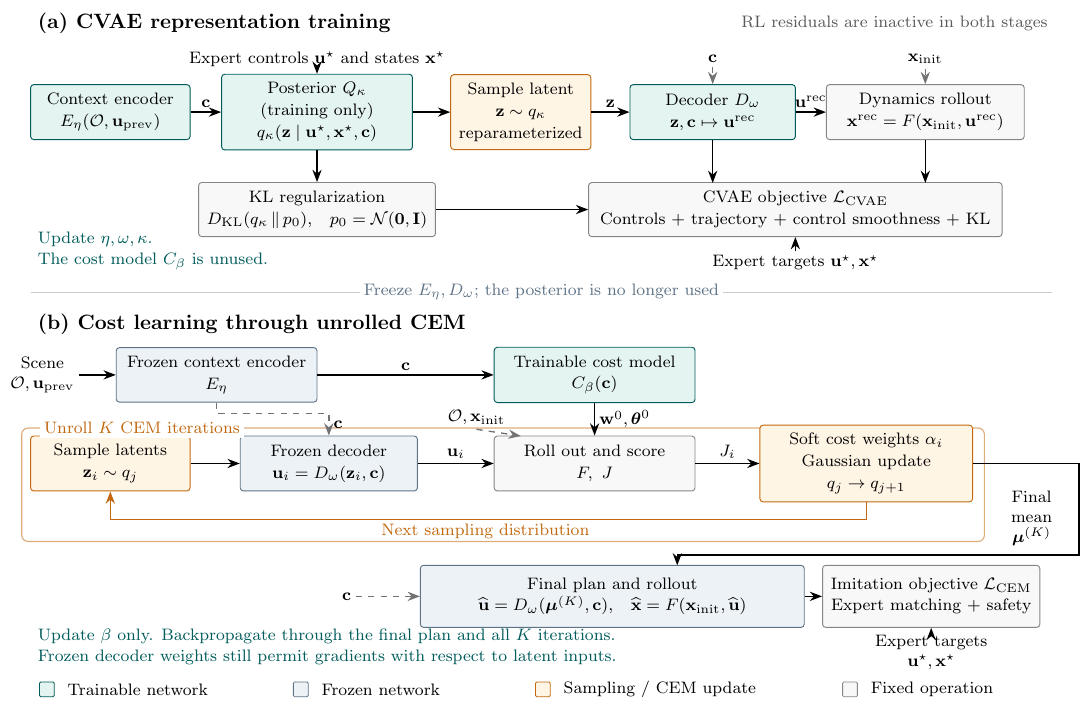}
  \caption{Two-stage imitation learning. (a) The CVAE learns to reconstruct
  expert controls and trajectories. (b) The cost model learns through
  unrolled CEM with the encoder and decoder frozen. The Stage~2 loss
  matches the final plan to the expert demonstration and applies lane
  and collision penalties to the final trajectory.}
  \label{fig:il-two-stage-v3}
  \vspace{-0.5cm}
\end{figure*}

We adopt a two-stage process, as shown in Fig.~\ref{fig:il-two-stage-v3}. The first stage learns the context encoder $E_\eta$ and decoder
$D_\omega$ through a conditional variational autoencoder (CVAE) \cite{sohn2015cvae}. The second stage fixes these networks and learns the nominal cost model
$C_\beta$ through the unrolled CEM solver. We describe both steps below.

\subsubsection{Stage 1: CVAE Representation Learning}
\label{sec:il-cvae-v3}

In the first stage, we use a CVAE~\cite{sohn2015cvae} to embed expert control sequences into a smooth latent space. Given the current observation and previous control input, the context encoder extracts a conditioning vector $\mathbf c=E_\eta(\mathcal O,\mathbf u_{\mathrm{prev}})$. During training, a separate posterior encoder $Q_\kappa$ takes the expert controls $\mathbf u^\star$, the expert states $\mathbf x^\star$, and the context $\mathbf c$ to parameterize a diagonal Gaussian posterior over the latent variable $\mathbf z$:
\begin{equation}
\begin{aligned}
(\mathbf m,\mathbf s)
&=Q_\kappa(\mathbf u^\star,\mathbf x^\star,\mathbf c),\\
q_\kappa(\mathbf z\mid\mathbf u^\star,\mathbf x^\star,\mathbf c)
&=\mathcal N\!\left(
  \mathbf m,\operatorname{diag}(\mathbf s^{\odot 2})
\right),
\end{aligned}
\label{eq:il-cvae-posterior-v3}
\end{equation}
The posterior encoder uses five features per expert state, comprising two scaled ego-relative position coordinates, the sine and cosine of heading, and scaled speed.
Here $\mathbf m$ and $\mathbf s$ denote the posterior mean and positive standard deviations. Using the reparameterization trick, we sample a latent vector from the posterior, decode it into a control sequence, and roll it out through the planner's dynamics model $F$:
\begin{equation}
\begin{aligned}
\boldsymbol\epsilon &\sim\mathcal N(\mathbf0,\mathbf I),\\
\mathbf z&=\mathbf m+\mathbf s\odot\boldsymbol\epsilon,\\
\mathbf u&=D_\omega(\mathbf z,\mathbf c),\\
\mathbf x
&=F(\mathbf x_{\mathrm{init}},\mathbf u).
\end{aligned}
\label{eq:il-cvae-reconstruction-v3}
\end{equation}

\noindent We measure reconstruction quality across both controls and states using weighted quadratic losses:
\begin{equation}
\begin{aligned}
\ell_u(\mathbf u,\mathbf u^\star)
&=\|\mathbf u-\mathbf u^\star\|_{\mathbf W_u}^{2},\\
\ell_x(\mathbf x,\mathbf x^\star)
&=\|\mathbf e_x\|_{\mathbf W_x}^{2},
\end{aligned}
\label{eq:il-reconstruction-losses-v3}
\end{equation}
where $\mathbf e_x$ stacks the state differences with each heading difference replaced by its sine, $\|\mathbf e\|_{\mathbf W}^{2}=\mathbf e^\top\mathbf W\mathbf e$, and $\mathbf W_u, \mathbf W_x$ are fixed, nonnegative diagonal matrices that balance the relative scales and weights of each error term. 

Stage~1 combines the reconstruction losses with KL regularization against
$p_0(\mathbf z)=\mathcal N(\mathbf0,\mathbf I)$ and the control smoothness loss
$\ell_{\mathrm{smooth}}(\mathbf u)=\frac{1}{2(H-1)}
\sum_{k=1}^{H-1}\|\bar{\mathbf u}_k-\bar{\mathbf u}_{k-1}\|_2^2$,
where $\bar{\mathbf u}_k$ is normalized componentwise by the nominal decoder
limits. The CVAE objective is

\begin{equation}
\begin{aligned}
\mathcal L_{\mathrm{CVAE}}(\eta,\omega,\kappa)
={}& \mathbb E_{\mathcal D,\boldsymbol\epsilon}\Bigl[
 \ell_u(\mathbf u,\mathbf u^\star)
 + \ell_x(\mathbf x,\mathbf x^\star)\\
&+ \frac{\lambda_{\mathrm{KL}}}{d_z}D_{\mathrm{KL}}(q_\kappa\Vert p_0)\\
&\quad{}
 + \lambda_{\mathrm{smooth}}\ell_{\mathrm{smooth}}(\mathbf u)\Bigr].
\end{aligned}
\label{eq:il-cvae-objective-v3}
\end{equation}

\noindent The expectation is over samples from the expert dataset $\mathcal D$
and the Gaussian noise $\boldsymbol\epsilon$. The KL term is averaged over
the $d_z$ latent dimensions. We minimize $\mathcal L_{\mathrm{CVAE}}$ jointly
with respect to $\eta$, $\omega$, and $\kappa$ with fixed loss weights.
Once training converges, we discard the posterior encoder $Q_\kappa$ and
retain $E_\eta$ and $D_\omega$ for the planning pipeline.

\subsubsection{Stage 2: Cost Learning Through CEM}
\label{sec:il-cost-v3}

In the second stage, we freeze the encoder and decoder parameters ($\eta$ and $\omega$) and train only the nominal cost parameters $\beta$ through the CEM pipeline shown in Fig.~\ref{fig:il-two-stage-v3}(b). Given an observation, the frozen context encoder produces $\mathbf c$, from which the cost model predicts $(\mathbf w^0,\boldsymbol\theta^0)=C_\beta(\mathbf c)$. These cost parameters are held fixed across all iterations of a single planning decision.

To evaluate the predicted cost, we unroll the $K$ CEM iterations in Alg.~\ref{alg:latent-cem-v3}. At each iteration, latent samples are drawn from the current Gaussian distribution, decoded via $D_\omega$, rolled out through $F$, and scored under $(\mathbf w^0,\boldsymbol\theta^0)$. The resulting soft cost weights update the latent Gaussian's mean and variance, from which the next iteration samples. After $K$ iterations, we decode the final latent mean and roll out the resulting controls:

\begin{equation}
\begin{aligned}
\widehat{\mathbf u}^{(K)}
=D_\omega(\boldsymbol\mu^{(K)},\mathbf c),\qquad
\widehat{\mathbf x}^{(K)}
=F(\mathbf x_{\mathrm{init}},\widehat{\mathbf u}^{(K)}).
\end{aligned}
\label{eq:il-cem-output-v3}
\end{equation}

Let $\mathbf h_{\mathrm{lane}}$ and $\mathbf h_{\mathrm{coll}}$
denote constraint values stacked over the horizon for lane boundaries and
nearby traffic actors, respectively. Non-positive values satisfy the
constraints. We define the corresponding soft penalties as

\begin{equation}
\begin{aligned}
\ell_{\mathrm{lane}}(\mathbf x;\mathcal O)
&=\|[\mathbf h_{\mathrm{lane}}(\mathbf x;\mathcal O)]_+\|_2^2,\\
\ell_{\mathrm{coll}}(\mathbf x;\mathcal O)
&=\|[\mathbf h_{\mathrm{coll}}(\mathbf x;\mathcal O)]_+\|_2^2,
\end{aligned}
\label{eq:il-safety-losses-v3}
\end{equation}
\noindent where $[\cdot]_+$ applies $\max(0,\cdot)$ element-wise.

We train $C_\beta$ through the following loss function.

\small
\begin{equation}
\begin{aligned}
\mathcal L_{\mathrm{CEM}}(\beta)
={}& \mathbb E_{\mathcal D,\boldsymbol\epsilon}\Bigl[
    \ell_u(\widehat{\mathbf u}^{(K)},\mathbf u^\star)
    + \ell_x(\widehat{\mathbf x}^{(K)},\mathbf x^\star)\\
&+ \lambda_{\mathrm{lane}}\,\ell_{\mathrm{lane}}(\widehat{\mathbf x}^{(K)};\mathcal O)\\
&+ \lambda_{\mathrm{coll}}\,\ell_{\mathrm{coll}}(\widehat{\mathbf x}^{(K)};\mathcal O)\Bigr].
\end{aligned}
\label{eq:il-cem-objective-v3}
\end{equation}
\normalsize

\noindent The first two terms match the final control and state sequences to the expert demonstration $(\mathbf x^\star,\mathbf u^\star)$. The last two terms penalize lane and collision violations along the final trajectory $\widehat{\mathbf x}^{(K)}$.

The unrolled CEM computation is differentiable almost everywhere. Automatic differentiation propagates gradients end-to-end from $\mathcal L_{\mathrm{CEM}}$ through the rollout to the final decoder, and all $K$ CEM iterations back to $C_\beta$. Although the parameters of $D_\omega$ and $F$ remain frozen, we retain their input derivatives so gradients can propagate through the latent space. In effect, Stage~2 teaches $C_\beta$ how to rank candidates within the latent representation shaped in Stage~1, updating only $\beta$ without requiring gradients through the simulator that generated the expert data.

\begin{figure*}[!t]
  \centering
  \includegraphics[width=\textwidth]{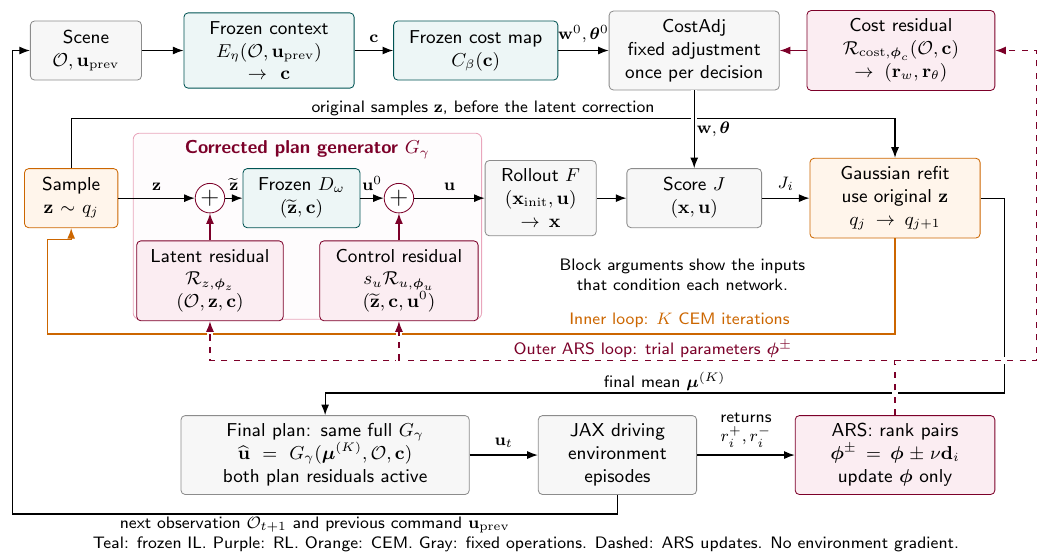}
  \caption{ARS fine-tuning of the latent, control, and cost residuals.
  Within each planning decision, CEM scores corrected plans and refits
  the Gaussian over the original latent samples. Across training episodes,
  paired returns guide the residual updates. The nominal networks remain frozen.}
  \label{fig:rl-training-v3}
\end{figure*}
\subsection{RL Fine-Tuning}
\label{sec:rl-v3}

\noindent Following the two-stage imitation learning pipeline, we use reinforcement learning (RL) to fine-tune closed-loop driving behavior within the same lightweight training simulator. During this phase, we keep the nominal encoder $E_\eta$, decoder $D_\omega$, and cost model $C_\beta$ frozen, optimizing only the three residual networks parameterized by
\begin{equation}
\boldsymbol\phi
=
\bigl(
\boldsymbol\phi_z^\top,
\boldsymbol\phi_u^\top,
\boldsymbol\phi_c^\top
\bigr)^\top.
\label{eq:rl-parameters-v3}
\end{equation}
Fig.~\ref{fig:rl-training-v3} illustrates how these residual modules enter the planning loop and how closed-loop episode returns guide their optimization.
\paragraph{Residual policy.}
At each planning step, the frozen encoder $E_\eta$ first extracts the context vector $\mathbf c$, and the cost residual network $\mathcal{R}_{\mathrm{cost},\boldsymbol\phi_c}$ adjusts the nominal cost outputs $(\mathbf w^0,\boldsymbol\theta^0)$ from the frozen $C_{\beta}$ via $\operatorname{CostAdj}$ (described in Appendix).  The resulting weights and parameters $(\mathbf w,\boldsymbol\theta)$ remain fixed across all CEM iterations for this planning step. Within the CEM loop, each sampled latent vector $\mathbf z$ is perturbed by the latent residual network  $\mathcal R_{z,\boldsymbol\phi_z}$ before decoding through $D_{\omega}$, and the resulting control sequence is further refined by the control residual network $\mathcal{R}_{u,\boldsymbol\phi_u}$. The planner then rolls out and scores these corrected trajectories while updating the sampling Gaussian over the original, unperturbed latent samples. After $K$ iterations, the same generator applies both residuals to produce the final control sequence, $\widehat{\mathbf u}=G_\gamma(\boldsymbol\mu^{(K)},\mathcal O,\mathbf c)$. 
\paragraph{Closed-loop evaluation.}
To evaluate a given residual parameter vector $\boldsymbol\phi$, we roll out the complete policy in closed loop within the training simulator. At each decision step, the agent executes the average of the initial controls from the final plan $\widehat{\mathbf u}$, receives the next observation, and replans. While the internal planning objective $J$ continues to score candidate trajectories inside CEM, the simulator reward accumulates into a scalar episode return that evaluates the overall driving behavior and serves as the learning signal for RL.

\paragraph{ARS update.}
We optimize $\boldsymbol\phi$ using augmented random search (ARS)~\cite{mania2018simple}. At each update step, we sample $n_{\mathrm d}$ random directions in parameter space to form symmetric perturbations:
\begin{equation}
\begin{aligned}
\mathbf d_i
&\sim\mathcal N(\mathbf0,\mathbf I),\\
\boldsymbol\phi_i^\pm
&=\boldsymbol\phi\pm\nu\mathbf d_i,
\qquad i=1,\ldots,n_{\mathrm d},
\end{aligned}
\label{eq:ars-perturbations-v3}
\end{equation}
where $\mathbf d_i$ matches the dimension of $\boldsymbol\phi$ and $\nu>0$ sets the perturbation scale. Holding each perturbed parameter vector fixed throughout an episode, we evaluate every pair in closed loop to obtain the corresponding episode returns $r_i^+$ and $r_i^-$.

We then rank the sampled directions by $\max(r_i^+,r_i^-)$ and retain the index set $\mathcal I_b$ of the top $b\leq n_{\mathrm d}$ directions. Given a return standard deviation $\sigma_r>0$ computed across the $2b$ selected rollouts, we update the residual parameters via
\begin{equation}
\boldsymbol\phi
\gets
\boldsymbol\phi
+
\frac{\alpha_{\mathrm{ARS}}}{b\,\sigma_r}
\sum_{i\in\mathcal I_b}
\bigl(r_i^+-r_i^-\bigr)\mathbf d_i,
\label{eq:ars-update-v3}
\end{equation}
where $\alpha_{\mathrm{ARS}}>0$ denotes the step size.

By relying purely on episode returns, ARS updates the residual parameters without differentiating through either the simulator or the CEM solver. This allows us to optimize the residuals directly on closed-loop driving performance while preserving the latent representation and decoder learned from demonstrations. 

\begin{figure*}[!t]
  \centering
  \begin{minipage}[t]{0.49\textwidth}
    \centering\footnotesize (a) Opposing traffic\par
    \includegraphics[width=\linewidth]{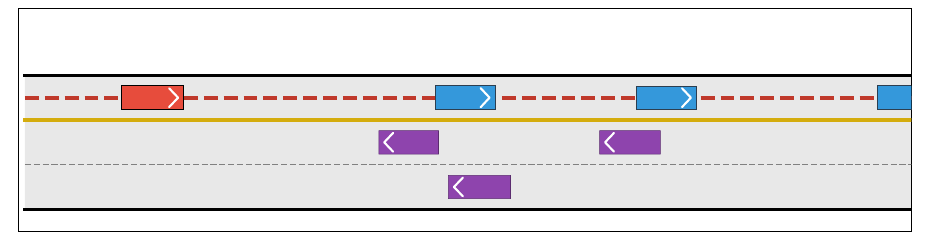}
  \end{minipage}\hfill
  \begin{minipage}[t]{0.49\textwidth}
    \centering\footnotesize (b) Changing lane count\par
    \includegraphics[width=\linewidth]{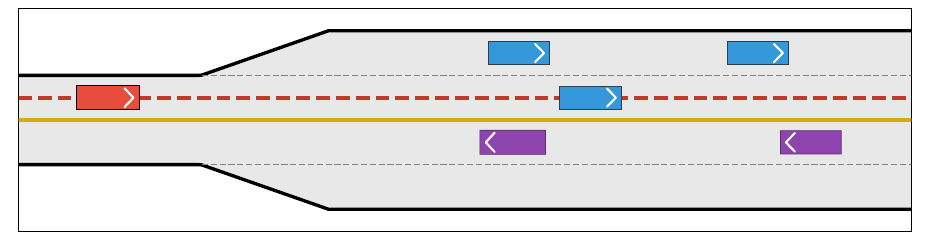}
  \end{minipage}\par\vspace{2pt}
  \begin{minipage}[t]{0.49\textwidth}
    \centering\footnotesize (c) Crossing traffic\par
    \includegraphics[width=\linewidth]{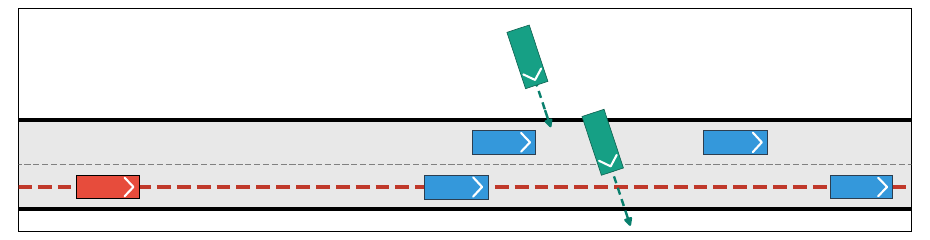}
  \end{minipage}\hfill
  \begin{minipage}[t]{0.49\textwidth}
    \centering\footnotesize (d) Merging traffic\par
    \includegraphics[width=\linewidth]{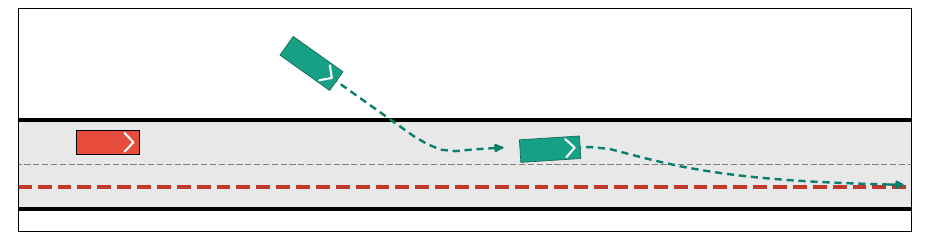}
  \end{minipage}
  \caption{Representative scenes from the custom JAX-based training simulator. Red denotes
  the ego vehicle, blue denotes forward traffic, purple denotes opposing
  traffic, and teal denotes crossing and merging vehicles. White arrowheads
  show vehicle travel direction. Dashed teal arrows show future simulated
  positions, and the dashed red line shows the reference line.}
  \label{fig:training-environment-v3}
\end{figure*}

\subsubsection{Reward and Policy Ensemble}
\label{sec:reward-ensemble-v3}

We evaluate each RL rollout through the episode return
\begin{equation}
r
=r_{\mathrm{prog}}+r_{\mathrm{pass}}
-p_{\mathrm{coll}}-p_{\mathrm{offroad}}-p_{\mathrm{smooth}}.
\label{eq:rl-episode-return-v3}
\end{equation}
Each term includes its weight and is summed over the episode.
The progress term rewards forward motion.
The passing term rewards lateral clearance during a pass and completed
overtakes.
The collision and off-road terms penalize vehicle overlap, road departure,
and proximity to road edges.
The smoothness term penalizes steering magnitude and changes in
acceleration or steering.

The numerical values of the reward and penalty terms influence the
learned behavior. For example, a large collision penalty and a small
progress reward can encourage slow, conservative driving. These 
are typically set manually through trial and error. We adopt an ensemble
approach that combines Conservative and Aggressive policy variants with
different reward settings or training conditions. We vary the relative
importance of progress with respect to collision and off-road penalties
(see Appendix~\ref{app:reward-components-v3}).
The two policy types are as follows.

\begin{itemize}[leftmargin=*]
    \item \textbf{Conservative:}
    This is the base policy. It is designed to prioritize safety,
    with less emphasis on progress.

    \item \textbf{Aggressive:}
    This policy emphasizes progress to encourage
    opportunistic lane changes and overtaking.
\end{itemize}


At each planning step, each ensemble member generates a control sequence.
We assess each predicted trajectory for obstacle contact and road-boundary clearance.
If no member has a finite plan, we apply full braking. Otherwise, $\mathcal A$
contains the members with finite plans, excluding those with predicted contact
when at least one contact-free plan is available.

We assess the retained members and their trajectories with a common score $s_i$,
based on obstacle clearance, time to a predicted collision, and
road-boundary clearance.
Let $\Delta x_i\geq0$ denote the predicted forward progress of member $i$.
We compute separate blending weights for acceleration and steering:
\begin{equation}
\widetilde w_i^{(q)}
=
\frac{\exp[-(s_i-\lambda_q\Delta x_i)/T_{\mathrm e}]}
{\displaystyle\sum_{i'\in\mathcal A}
 \exp[-(s_{i'}-\lambda_q\Delta x_{i'})/T_{\mathrm e}]},
\qquad q\in\{a,\delta\},
\label{eq:ensemble-weights-v3}
\end{equation}
where $T_{\mathrm e}>0$ is the blending temperature.
We use $\lambda_a>\lambda_\delta$, so progress has more influence on
the acceleration weights than on the steering weights.
These coefficients control blending and are separate from the
training reward weights.

We sort the retained members by predicted lateral displacement at $1.0\,\mathrm{s}$ and
split the list wherever adjacent displacements differ by more than $1.75\,\mathrm{m}$.
We keep the group with the largest total preliminary steering weight and
denote it by $\mathcal G\subseteq\mathcal A$. Starting from the preliminary
weights in \eqref{eq:ensemble-weights-v3}, we zero the weights outside
$\mathcal G$, smooth the weights within it, drop small weights, and
renormalize each channel. We denote the resulting final weights by
$w_i^{(a)}$ and $w_i^{(\delta)}$. They are nonnegative, zero outside
$\mathcal G$, and sum to one for each control channel.

Let $\widehat{\mathbf u}_i$ denote the control sequence planned by member $i\in\mathcal A$. Furthermore, let $(a_{\mathrm{cmd}, i},\delta_{\mathrm{cmd}, i})$ be the one-step commanded acceleration and steering computed from this sequence. The blended command is then given by:

\begin{equation}
\begin{aligned}
a_{\mathrm{ens}}
=\sum_{i\in\mathcal G}w_i^{(a)}a_{\mathrm{cmd},i}, \qquad
\delta_{\mathrm{ens}}
=\sum_{i\in\mathcal G}w_i^{(\delta)}\delta_{\mathrm{cmd},i}.
\end{aligned}
\label{eq:ensemble-controls-v3}
\end{equation}
An active brake request from a member can override $a_{\mathrm{ens}}$.
The resulting command is sent to the controller without a second collision
or road-boundary check.
Table~\ref{tab:appendix-ensemble-constants-v3} gives the assessment and blending constants.

\subsubsection{Simplified Training Environment}

Closed-loop ARS episodes use a custom lightweight simulator built on JAX that can be batched across GPUs for scalable RL fine-tuning. Its roads are straight and follow the longitudinal $x$-axis. Road edges set the lateral limits along the y-axis. The simulator provides the ego state, nearby actor states, and road bounds as numerical observations to the policy.

The lightweight simulator is configurable. For each episode, it samples the speed limit, traffic density, longitudinal goal, and the length and width of nearby vehicles. Some vehicles move in the ego direction. Opposing traffic appears in some episodes, as shown in Fig.~\ref{fig:training-environment-v3}(a). The number of open lanes can change in both travel directions (Fig.~\ref{fig:training-environment-v3}(b)). Other vehicles can cross the road (Fig.~\ref{fig:training-environment-v3}(c)) or merge into the forward flow at different angles (Fig.~\ref{fig:training-environment-v3}(d)). The reference line moves between lanes at sampled locations and over sampled transition lengths.

Background vehicles use the Intelligent Driver Model (IDM)~\cite{treiber2000congested} for longitudinal car following. The Minimizing Overall Braking Induced by Lane Changes (MOBIL) model~\cite{kesting2007mobil} selects lane changes based on predicted acceleration gain and safety checks for nearby vehicles. Vehicles leave lanes that end ahead when a sufficient gap is available in the adjacent inner lane. A steering controller moves each vehicle toward its target lane center. Crossing and merging traffic use hand-crafted car-following and yielding rules based on vehicle gaps and predicted path conflicts. Some crossing vehicles also move at a fixed speed, providing scenarios of non-cooperating traffic.

\section{Experimental Setup}

\subsection{Implementation Details}
\noindent We built our training and inference pipeline on JAX~\cite{jax2018github} and Equinox~\cite{kidger2021equinox}, with the CEM trajectory optimizer planning over a horizon of $H = 60$ steps (a 6~s time frame). To collect expert data for IL, we adapted the method in~\cite{10993332} to an autonomous driving setting and ran it in our custom simulator. Each data collection episode used a local longitudinal goal randomly sampled between 30 and 80~m and variable traffic moving at speeds between 0--15~m/s. After filtering out scenarios with collisions, the final training corpus totaled 3,740 episodes and 1.18~million samples. Each sample comprises the ego state, road bounds (points sampled from the upper and lower boundaries), up to ten surrounding actors, the previous control input, and a 60-step expert trajectory with its corresponding acceleration and steering sequences. 




\subsubsection{IL and RL Training Details}
\label{sec:training-details}

The hyperparameters used for both IL and RL training are provided in Table~\ref{tab:training-hparams} in Appendix~\ref{app:training-hparams-v3}.

\noindent\textbf{Imitation learning.} We use AdamW for both stages of IL training, with minibatches sampled uniformly at random from the expert dataset $\mathcal D$. In the first stage, we jointly train $E_\eta$, $Q_\kappa$, and $D_\omega$ for 5{,}000 steps using a batch size of 1{,}024. In the second stage, we unroll $K=5$ CEM iterations, each with $N=64$ samples, starting from a unit-variance Gaussian distribution in the latent space. The softmax temperature gradually decreases from 10 to 1 across these iterations, to allow the search to consider a wider range of samples initially before focusing more on those with lower costs. Gradients are propagated through all five CEM iterations to train $C_\beta$ for 1{,}000 steps using a batch size of 1{,}024.

\noindent\textbf{RL fine-tuning.} Starting from the IL-trained policy, we train each ensemble member separately using Augmented Random Search (ARS), with the corresponding reward settings given in Appendix~\ref{app:reward-components-v3}. At each ARS iteration, we sample $n_{\mathrm d}=256$ perturbation directions over the 24{,}116 residual parameters. This yields $2n_{\mathrm d}=512$ perturbed policies, which we evaluate in parallel on a single GPU. Each policy runs for one episode of 500 simulation steps (50~s), giving a total of 256{,}000 simulator steps per iteration. We then select the top $b=25$ directions to update the policy, while gradually reducing the step size from 0.02 to 0.005 using a cosine schedule. During both RL training and deployment, CEM uses the same number of samples ($N=64$) and iterations ($K=5$).

\subsubsection{Transfer to Curved Roads} 
\begin{figure*}[!t]
  \centering
  \begin{minipage}[t]{0.495\textwidth}
    \centering\footnotesize (a) Frenet frame\par
    \includegraphics[width=\linewidth]{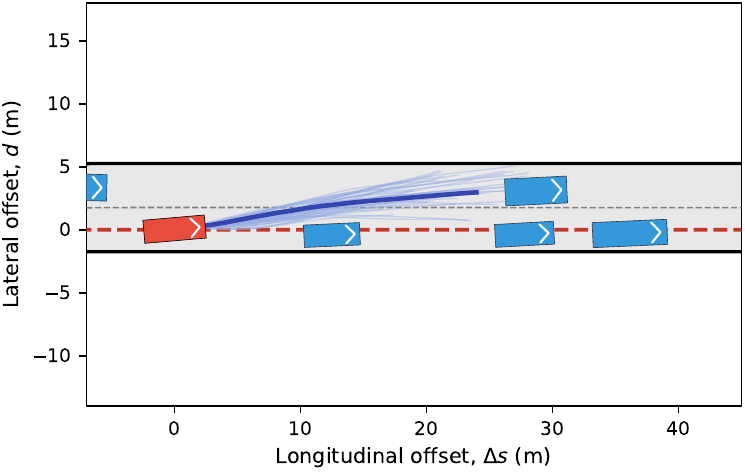}
  \end{minipage}\hfill
  \begin{minipage}[t]{0.495\textwidth}
    \centering\footnotesize (b) World frame\par
    \includegraphics[width=\linewidth]{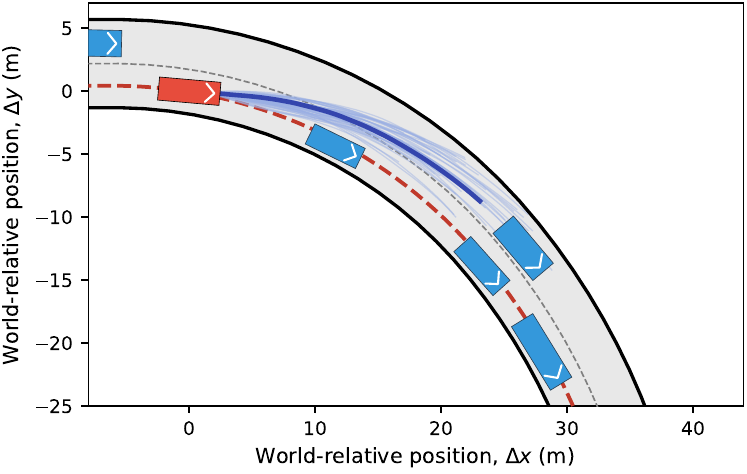}
  \end{minipage}
  \caption{The same lane-change plan in (a) Frenet and (b) world coordinates.
  Red marks the ego vehicle, blue marks surrounding traffic, and the dashed
  red line marks the reference. Dark blue shows the selected plan and light
  blue shows sampled CEM trajectories. Other lanes, their traffic, and one
  candidate outside the two shown lanes are omitted.}
  \label{fig:carla-frenet-transfer}
\end{figure*}

We assume that the straight-road scenario used in training is, in fact, a Frenet-frame representation of a curved road. As a result, we can take the position, velocity, and heading trajectories obtained on the straight roads and align them with the road curvature using the simple Frenet-to-Global transformation rules \cite{liniger2020safe} (see Fig.~\ref{fig:carla-frenet-transfer}). More specifically, given the straight-road position, velocity, acceleration, steering, etc., we use \cite{liniger2020safe} (specifically eqn. (1) from it) to compute the global-frame acceleration and steering.  Moreover, we employ additional post-processing, such as clipping the control inputs to satisfy the bounds and limiting vehicle speed during steep 90-degree turns. 

\subsection{Evaluation Benchmarks}
\subsubsection{Longest6 v2} Longest6 v2 adapts the original Longest6 routes~\cite{9863660} to Leaderboard~2.0~\cite{jaeger2025carl} and comprises 36 routes across Town01--Town06, with predefined Leaderboard scenarios. Each route is repeated three times (108 LCEM runs) for better statistical validation. CARLA~0.9.15 was used with the Leaderboard's Lincoln MKZ~2020 ego settings, and scores came directly from the Leaderboard~2.0 evaluator, including minimum-speed penalties, 180~s blocked termination, route-deviation termination, route time limits, and scenario timeouts. 

\subsubsection{Custom Dynamic Benchmark} The Longest6 v2 involves high-speed traffic and thus creates limited opportunities for overtaking and lane changes. To explicitly test our approach and the baselines' ability to generate these behaviors, we created a benchmark with slow-moving traffic, which we call the dynamic benchmark. We created 18 routes—six each in Town03, Town05, and Town10HD—in which neighboring vehicles drive at 10--50\% of the road speed limit using the CARLA traffic manager. Background traffic density is 15 vehicles per driving-lane kilometer with
10\% random variation and a floor of 100 vehicles. The
benchmark also stages pedestrian crossings at
2~m/s and bicycle crossings at 3~m/s. It places three crossing events per
route kilometer, at least 60~m apart, and activates a crossing when the ego
comes within 20~m. The main six-sweep comparison schedules 360 crossings per method.

This benchmark has a 2,400~s budget per episode. The benchmark ends an episode as completed after at least 99\% recorded progress. An episode ends as off-route if the ego vehicle is 30 m or more away from the reference line, or if the route progress it makes while more than 15 m from the reference line exceeds 30\% of the route length. Infractions are recorded but do not terminate the episode. The 180~s Leaderboard agent-blocked termination is not applied to evaluations in this benchmark.

\subsubsection{Custom Static Benchmark} We create a dedicated set of evaluations wherein the neighboring vehicles are static. The main motivation was to test our approach and the baselines' ability to navigate around parked cars. We used the same route and towns as the custom dynamic benchmark. Each episode
has 110--120 vehicles, including 8--41 parked along the route at least 33--43~m apart.  It has no
staged pedestrian or bicycle crossings. Furthermore, the evaluation does not score  traffic-light
and stop-sign infractions.

\subsection{Baselines}
\noindent We compare our approach with the following baselines:

\noindent \textbf{PlanT:} This is an imitation-learned, object-centric planning transformer
\cite{renz2022plant}. For Longest6 v2, we report the PlanT results from
Jaeger et al.~\cite{jaeger2025carl}. The custom dynamic benchmark uses the
original PlanT-medium 3$\times$ MAP-track checkpoint (epoch 47). 


\noindent \textbf{PDM-Lite:} This is the privileged rule-based expert introduced with DriveLM
\cite{sima2024drivelm}. It uses the HD map and ground-truth information about neighboring vehicles to perform collision checks and lane adherence at 20~Hz replanning. 


\noindent \textbf{CaRL:} This is a privileged reinforcement-learning planner trained in CARLA with PPO
and a route-completion reward~\cite{jaeger2025carl}. It consumes bird's-eye-view
semantic inputs and predicts vehicle controls with a convolutional policy. 
We use CaRL v1.1, report its published Longest6 v2 result, and evaluate the released checkpoint on custom benchmarks.

\noindent \textbf{Think2Drive:} This is a privileged reinforcement-learning planner based on the DreamerV3 latent world model and an actor--critic policy~\cite{li2024think2drive}. In the reproduction by Jaeger et al.~\cite{jaeger2025carl}, it receives bird's-eye-view and scalar inputs with observation history and selects from 30 discrete actions at a 10~Hz decision rate.

\noindent \textbf{Roach:} This is a privileged reinforcement-learning planner trained with PPO~\cite{zhang2021roach}. It maps bird's-eye-view inputs to continuous vehicle controls and uses a shaped driving reward.

These baselines cover the main policy designs considered in our analysis. 
\begin{itemize}[leftmargin=*]
    \item \textbf{PDM-Lite:} Whether learning maneuver generation
    and evaluation can improve driving behavior beyond manually
    specified planning rules.

    \item \textbf{PlanT:} Whether online search over a learned
    trajectory representation improves maneuver selection compared
    with directly predicting expert-like waypoints.

    \item \textbf{CaRL and Roach:} Whether learning to guide an
    explicit trajectory optimizer offers advantages over learning
    a direct mapping from observations to vehicle controls.

    \item \textbf{Think2Drive:} Whether evaluating and refining
    alternative trajectories during deployment offers advantages
    over using model-based rollouts to train an action-selection
    policy.
\end{itemize}

\subsection{Metrics}
\label{sec:metrics}
\noindent We evaluate performance using the Leaderboard~2.0 metrics, where the driving score (DS) for an episode \(i\) weights route completion (RC) by an infraction penalty (IP):
\begin{equation}
  \begin{aligned}
  \mathrm{IP}_i={}&0.5^{n_{\mathrm{ped}}}\,0.6^{n_{\mathrm{veh}}}\,
    0.65^{n_{\mathrm{stat}}}\\
    &{}\cdot 0.7^{n_{\mathrm{red}}}\,0.8^{n_{\mathrm{stop}}}\,
    0.7^{n_{\mathrm{to}}}\,0.7^{n_{\mathrm{yield}}}\\
    &{}\cdot\left(1-\frac{p_{\mathrm{out}}}{100}\right)
    \prod_{s=1}^{n_{\mathrm{ms}}}
    \left(0.7+0.3\frac{m_s}{100}\right),\\
  \mathrm{DS}_i(\%)={}&\max\!\left(\mathrm{RC}_i(\%)\,\times\,\mathrm{IP}_i,\,0\right).
  \end{aligned}
  \label{eq:benchmark-score}
\end{equation}
Here, the exponents count collisions with pedestrians ($n_{\mathrm{ped}}$), vehicles($n_{\mathrm{veh}}$) (including bicycles), and static objects ($n_{\mathrm{stat}}$), alongside red-light violations ($n_{\mathrm{red}}$), missed stop signs($n_{\mathrm{stop}}$), scenario timeouts (\(n_{\mathrm{to}}\)), and failures to yield (\(n_{\mathrm{yield}}\)). The term \(p_{\mathrm{out}}\) represents the percentage of the route taken outside the allowed lanes. The product runs over the \(n_{\mathrm{ms}}\) minimum-speed infractions. To detect them, we divide the route into segments, and \(m_s\) denotes the mean speed of the ego vehicle in the \(s\)th infracting segment as a percentage of the mean speed of the surrounding traffic.

For the custom datasets, we evaluate $\mathrm{IP}_i$ by setting \(n_{\mathrm{to}}=n_{\mathrm{yield}}=0\) since these scenarios are created to explicitly test the ego-vehicle's ability to overtake and change lanes among slow-moving traffic. For the same reason, we also remove the minimum-speed infraction penalty (last term in \eqref{eq:benchmark-score}).

We report the number of pedestrian collisions (Ped), vehicle
collisions including bicycles (Veh), and minimum-speed infractions
(MS) per kilometer driven. We also report the average planner
runtime (Time) in milliseconds. For our local evaluations, DS and
RC are given as percentages, with the mean and population standard
deviation computed across sweeps and rounded to the nearest integer.
We run three sweeps of 36 routes each on Longest6 v2. For the main
dynamic and static experiments on our custom benchmarks, we run
six and three sweeps, respectively, with 18 routes per sweep.
All methods evaluated on the custom benchmarks use the same scene
seeds.

We consider a run to be a clean success if the vehicle completes
the route without any charged collisions and stays within the
permitted lanes throughout the run. The percentage of such runs
is reported as Clean (Fig.~\ref{fig:success-benchmarks}).
We do not count red-light or stop-sign violations when computing
this metric.

For Longest6 v2, we run our own evaluations of LCEM and its
unstructured ablation. Results for the other methods are taken
from Table~5 of Jaeger et al.~\cite{jaeger2025carl}, with the CaRL
results taken from the version hosted by the authors. Where
available, we also include the standard deviations reported
across training seeds in the original work.

We measure runtime from the start of the timed call to the point
at which the control command is ready. Depending on the method,
this includes observation preparation, frame conversion, ensemble
safety checks, and control postprocessing. Note that for LCEM,
we only measure the calls where a new plan is computed, whereas
the reported runtime for other methods may also include calls
where a previous control command is reused.


\section{Results and Discussion}
\noindent In this section, we evaluate whether LCEM can sustain effective driving in CARLA after
being trained exclusively in a lightweight simulator with straight roads.
The evaluation includes Longest6 v2 and custom benchmarks with
slow-moving traffic and static parked vehicles. We organize the results
around three research questions:
\begin{enumerate}[leftmargin=*, label=\textbf{RQ\arabic*:}]
    \item \textbf{Transfer performance:}
    Can LCEM achieve competitive performance against established
    driving baselines in CARLA?

    \item \textbf{Capabilities and limits:}
    What factors explain variations in LCEM's performance across
    benchmarks, and what can be learned about the limitations and
    potential of zero-shot transfer?

    \item \textbf{Role of policy structure:}
    What do the findings from \textbf{RQ1} and \textbf{RQ2} reveal
    about the importance of embedding an explicit trajectory
    optimization process in the policy architecture?
\end{enumerate}

\begin{table}[!t]
  \centering
  \footnotesize
  \renewcommand{\arraystretch}{1.08}
  \setlength{\tabcolsep}{2.5pt}
  \resizebox{\columnwidth}{!}{%
  \begin{tabular}{l|c|c|c|c|c|c}
    \hline
    \textbf{Method} & \textbf{DS (\%) $\uparrow$}
      & \textbf{RC (\%) $\uparrow$} & \textbf{Ped $\downarrow$}
      & \textbf{Veh $\downarrow$} & \textbf{MS $\downarrow$}
      & \textbf{Time (ms) $\downarrow$} \\
    \hline
    PDM-Lite~\cite{sima2024drivelm} & \(\mathbf{73}\) & \(\mathbf{100}\)
      & \(\mathbf{0.00}\) & \(\underline{0.18}\) & 7.67 & 9 \\
    \hline
    LCEM (Ensemble) & \benchresult{61}{2}
      & \benchresult{91}{2} & 0.03
      & 0.35 & \(\mathbf{1.35}\) & 28 \\
    CaRL~\cite{jaeger2025carl} & \(\mathbf{73}\)
      & 83 & \(\underline{0.01}\)
      & \(\mathbf{0.17}\) & \(\underline{1.67}\) & \(\mathbf{5}\) \\
    PlanT~\cite{renz2022plant} & \secondbenchresult{62}{2}
      & \secondbenchresult{96}{2} & 0.07
      & 0.43 & 3.18 & 18 \\
    Roach~\cite{zhang2021roach} & \benchresult{22}{14}
      & \benchresult{77}{19} & 0.45 & 2.42 & 7.12 & 7 \\
    Think2Drive~\cite{li2024think2drive} & \benchresult{7}{1}
      & \benchresult{39}{19} & 0.97 & 2.55 & 18.05 & \(\underline{6}\) \\
    \hline
  \end{tabular}%
  }\par\vspace{6pt}
  \refstepcounter{table}\label{tab:longest6-results}
  \parbox{\columnwidth}{\footnotesize Table~\thetable:
  Driving performance and planner runtime on Longest6 v2.
  The LCEM ensemble uses the original route references.
  In the results tables, bold marks the best values, including ties.
  Underlining marks the next distinct value where shown.}
\end{table}

\begin{table}[!t]
  \centering
  \scriptsize
  \renewcommand{\arraystretch}{1.08}
  \setlength{\tabcolsep}{2pt}
  \begin{tabular}{l|c|c|c|c|c}
    \hline
    \textbf{Method} & \textbf{DS (\%) $\uparrow$}
      & \textbf{RC (\%) $\uparrow$} & \textbf{Ped $\downarrow$}
      & \textbf{Veh $\downarrow$} & \textbf{Time (ms) $\downarrow$} \\
    \hline
    LCEM (Ensemble) & \bestbenchresult{77}{5}
      & \bestbenchresult{86}{3} & \(\mathbf{0.00}\)
      & \(\mathbf{0.09}\) & 21.41 \\
    PlanT & \benchresult{48}{4} & \benchresult{67}{4}
      & 0.14 & 0.17 & 28.40 \\
    PDM-Lite & \benchresult{61}{7} & \benchresult{77}{8}
      & 0.01 & 0.29 & 14.09 \\
    CaRL & \benchresult{57}{3} & \benchresult{83}{4}
      & 0.04 & 0.96 & \(\mathbf{4.97}\) \\
    \hline
  \end{tabular}\par\vspace{6pt}
  \refstepcounter{table}\label{tab:dynamic-carl-results}
  \parbox{\columnwidth}{\footnotesize Table~\thetable:
  Driving performance and planner runtime on the custom dynamic benchmark,
  where slow-moving traffic creates opportunities for overtaking and lane changes.}
\end{table}
\begin{table}[!t]
  \centering
  \scriptsize
  \renewcommand{\arraystretch}{1.08}
  \setlength{\tabcolsep}{2pt}
  \begin{tabular}{l|c|c|c|c}
    \hline
    \textbf{Method} & \textbf{DS (\%) $\uparrow$}
      & \textbf{RC (\%) $\uparrow$} & \textbf{Veh $\downarrow$}
      & \textbf{Time (ms) $\downarrow$} \\
    \hline
    LCEM (Ensemble) & \bestbenchresult{99}{1}
      & \bestbenchresult{99}{1} & \(\mathbf{0.00}\) & 21.41 \\
    PDM-Lite & \benchresult{74}{3}
      & \benchresult{76}{3} & 0.13 & 7.93 \\
    CaRL & \benchresult{26}{5} & \benchresult{27}{4}
      & 0.23 & \(\mathbf{3.85}\) \\
    \hline
  \end{tabular}\par\vspace{6pt}
  \refstepcounter{table}\label{tab:static-carl-results}
  \parbox{\columnwidth}{\footnotesize Table~\thetable:
  Driving performance and planner runtime on the custom static benchmark,
  where the ego vehicle must navigate around parked vehicles along the route.}
\end{table}

\subsection{Overall Transfer Performance in CARLA}
\label{sec:overall-transfer}
\noindent Tables~\ref{tab:longest6-results}--\ref{tab:static-carl-results} report results on Longest6 v2 and the
custom benchmarks with slow-moving traffic and static vehicles. Since the evaluation rules differ slightly across the three
benchmarks, we compare methods within each benchmark.

\noindent\textbf{Longest6 v2.}
Table~\ref{tab:longest6-results} shows that LCEM achieves a driving score of $61 \pm 2$ and
a route completion of $(91 \pm 2)\%$. Its mean driving score is one point
below PlanT and twelve points below CaRL, while its route completion is eight
percentage points above CaRL and five percentage points below PlanT.
LCEM also outperforms Roach and Think2Drive on both metrics. CaRL and PDM-Lite
share the highest driving score at $73$. PDM-Lite has the highest route
completion at $100\%$.

\noindent\textbf{Custom dynamic benchmark.}
Table~\ref{tab:dynamic-carl-results} compares LCEM with PDM-Lite, CaRL, and PlanT in slow-moving traffic. We did not include Think2Drive and Roach, as they performed poorly on the Longest6 v2 benchmark. This benchmark requires the ego vehicle to frequently overtake slower vehicles and change lanes to maintain progress toward its goal while remaining within the lanes permitted for its direction of travel.
LCEM achieves the highest mean driving score and route completion among the evaluated methods, at $77 \pm 5$ and $(86 \pm 3)\%$, respectively. Its driving score
exceeds that of PDM-Lite, the next-best method on this metric, by about $17$
points. LCEM also records the lowest vehicle-collision rate, at $0.09$
collisions per kilometer driven, compared with $0.17$ for PlanT,
$0.29$ for PDM-Lite, and $0.96$ for CaRL. CaRL's route completion is $83\%$, which is about $3$ percentage points below
that of LCEM, but its driving score is about $20$ points lower.

\noindent\textbf{Custom static benchmark.}
Table~\ref{tab:static-carl-results} compares LCEM with PDM-Lite and CaRL in scenes containing stationary vehicles
along the route. We did not evaluate PlanT on this benchmark. LCEM achieves a driving score of $99 \pm 1$ and a route completion of $(99 \pm 1)\%$. PDM-Lite reaches a driving
score of $74$ and a route completion of $76\%$, while CaRL reaches
$26$ and $27\%$, respectively. LCEM therefore outperforms PDM-Lite
by about $26$ driving-score points and CaRL by about $73$ points.

\begin{figure}[!t]
  \centering
  \includegraphics[width=\columnwidth]{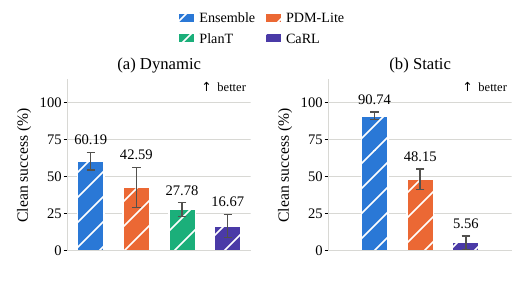}
  \caption{Clean success on the custom dynamic (a) and static (b) benchmarks.
  Bars show mean clean success, and error bars show population standard
  deviations across six dynamic and three static sweeps. PlanT was evaluated
  on dynamic traffic only.}
  \label{fig:success-benchmarks}
\end{figure}

Fig.~\ref{fig:success-benchmarks} compares clean success rates on the
custom benchmarks using the definition in Section~\ref{sec:metrics}.

On the dynamic benchmark, LCEM achieves a clean success rate of $60.19\%$, compared with $42.59\%$ for PDM-Lite, $27.78\%$ for PlanT, and $16.67\%$ for CaRL. LCEM therefore outperforms PDM-Lite, the strongest baseline on this measure, by $17.60$ percentage points. Although CaRL and LCEM have similar mean route completion in Table~\ref{tab:dynamic-carl-results}, LCEM completes a much larger share of runs without the specified violations, as is evident from the clean success rate in Fig.~\ref{fig:success-benchmarks}(a).

On the static benchmark, LCEM achieves a clean success rate of $90.74\%$, compared with $48.15\%$ for PDM-Lite and $5.56\%$ for CaRL. Its advantage over PDM-Lite is $42.59$ percentage points. These results show that LCEM's gains on the custom benchmarks extend to completing entire routes while meeting both the collision-avoidance and lane-adherence criteria.

\begin{mdframed}
Together, these results provide a clear affirmative answer to \textbf{RQ1}. Despite being trained exclusively in simple scenes, the LCEM policy transfers zero-shot to complex CARLA benchmarks---achieving results comparable to several baselines on Longest6 v2 and outperforming the evaluated baselines on custom benchmarks that demand maneuvers beyond simple vehicle following.
\end{mdframed}

\subsection{Understanding Performance Across Benchmarks}

\noindent Tables~\ref{tab:longest6-results}--\ref{tab:static-carl-results} compare LCEM with the evaluated baselines and address \textbf{RQ1}. In addition to these overall results, we examine why LCEM performs differently across the benchmarks (\textbf{RQ2}). We first consider the factors that limit its performance in Longest6 v2 and then discuss the driving behaviors that help explain its stronger results in custom benchmarks. Through this analysis, we aim to understand better where zero-shot transfer works well and where it struggles. The findings also help us discuss the role of explicit trajectory optimization in the policy architecture (\textbf{RQ3}).

\begin{figure*}[!t]
  \centering
  \begin{minipage}[t]{0.49\textwidth}
    \centering
    \includegraphics[width=\linewidth]{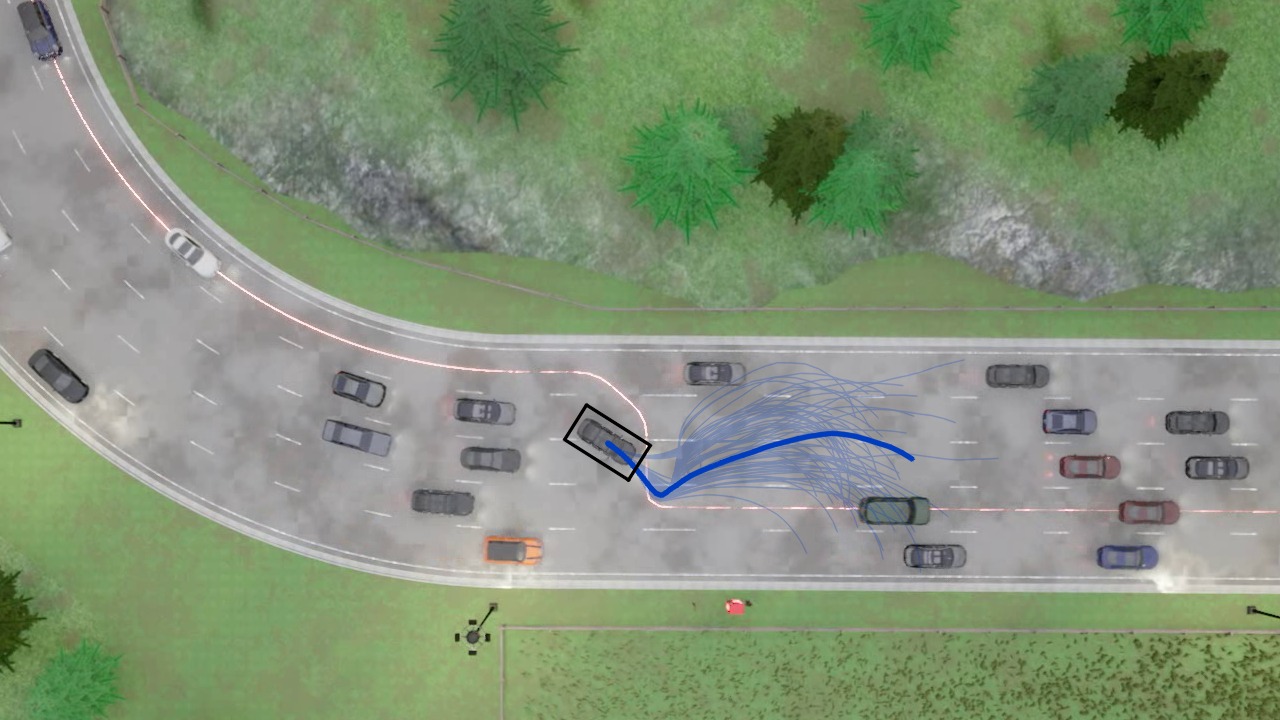}
    \par\footnotesize (a) Original reference
  \end{minipage}\hfill
  \begin{minipage}[t]{0.49\textwidth}
    \centering
    \includegraphics[width=\linewidth]{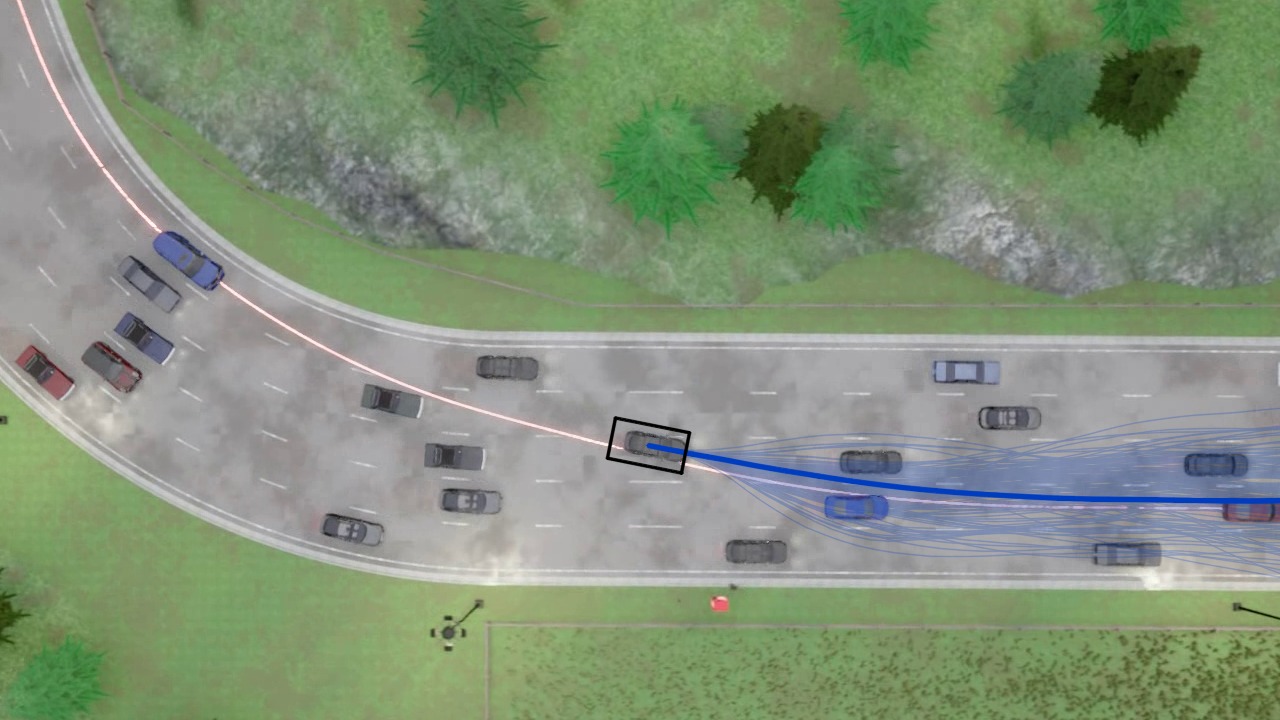}
    \par\footnotesize (b) Stretched reference
  \end{minipage}
  \caption{Three-lane change on Longest6 v2 route~30 (Town06) with the
  original (a) and stretched (b) reference lines. Bold blue shows the plan
  of the member with the largest sum of acceleration and steering blend
  weights. Faint blue lines show sampled CEM trajectories. The black box
  marks the ego vehicle, and the red line marks the reference. Travel is
  from left to right.}
  \label{fig:longest6-lane-change}
\end{figure*}

\subsubsection{Reference Line Geometry Plays a Key Role}

LCEM uses a Frenet-to-world transformation to map trajectories planned in the straight-road representation onto CARLA roads. The reference line determines how well these trajectories follow the actual road geometry, which in turn affects the acceleration and steering commands derived from them. However, some default reference lines in Longest6 v2 contain sharp changes in direction that disrupt this transformation (see Fig.\ref{fig:longest6-lane-change}). In these situations, the vehicle may slow down considerably or collide while attempting to follow the planned trajectory.

\begin{table}[!t]
  \centering
  \scriptsize
  \renewcommand{\arraystretch}{1.08}
  \setlength{\tabcolsep}{2pt}
  \begin{tabular}{l|c|c|c|c|c}
    \hline
    \textbf{Reference line} & \textbf{DS (\%) $\uparrow$}
      & \textbf{RC (\%) $\uparrow$} & \textbf{Ped $\downarrow$}
      & \textbf{Veh $\downarrow$} & \textbf{MS $\downarrow$} \\
    \hline
    Original & \benchresult{61}{2} & \benchresult{91}{2}
      & 0.03 & \(\mathbf{0.35}\) & 1.35 \\
    Smoothed & \bestbenchresult{68}{4} & \bestbenchresult{98}{1}
      & \(\mathbf{0.02}\) & 0.36 & \(\mathbf{1.11}\) \\
    \hline
  \end{tabular}\par\vspace{6pt}
  \refstepcounter{table}\label{tab:longest6-smoothing}
  \parbox{\columnwidth}{\footnotesize Table~\thetable:
  LCEM with original and smoothed reference lines on Longest6 v2.
  Both rows use the same ensemble, evaluator routes, scenarios, and scoring.
  The original result is from Table~\ref{tab:longest6-results}.}
\end{table}

To test our hypothesis, we repeated the Longest6 v2 comparison (Table~\ref{tab:longest6-smoothing}) by smoothing the reference route waypoints. Specifically, we stretch the reference line's lane change over 60 m per lane and taper the corridor over 30 m per lane where the lane count changes. This combined pre-processing increased the driving score from 61 to 68 and route completion from 91\% to 98\%, while retaining the original evaluator routes, route lengths, scenarios, and scoring. These results demonstrate the importance of the geometric representation used to transfer our learned policy to the target environment.


For the custom benchmarks, we use reference lines that avoid such sharp bends, providing better conditions for the Frenet-based transformation. This partly explains why LCEM performs better in these scenarios. Overall, the results show that successful transfer depends not only on the driving behavior learned during training, but also on how the planned trajectories are mapped onto the target environment.

\subsubsection{Differences in Neighboring Vehicle Motion Affect Transfer}

Another important difference between the training and evaluation environments is how surrounding vehicles respond to the ego vehicle. The lightweight simulator models traffic behavior using IDM for car-following and MOBIL for lane changes. This allows nearby vehicles to adjust their speeds and lanes in response to the ego vehicle's actions. As a result, some interactions during training are resolved partly because surrounding vehicles react in ways that help avoid collisions. Vehicles in the CARLA benchmark follow different rules, hence creating a difference between the interactions experienced during training and those encountered during evaluation.

Especially in Longest6 v2, where vehicles can move at high speeds in some scenarios without slowing down, our LCEM policy has less time to adapt and correct itself when neighboring vehicles do not react as they did during training. In contrast, vehicles in the dynamic benchmark move more slowly, allowing interactions to develop more gradually. The slower interactions may contribute to the stronger results on the dynamic benchmark. Reference geometry, scenario composition, and scoring also differ between the benchmarks.

In the static benchmark, interaction mostly results from the ego vehicle rounding the parked vehicles. With the other vehicles parked, this benchmark removes the need to anticipate their reactions. LCEM performs better than the baselines evaluated in these scenes.

These observations suggest that a policy's ability to transfer from a simplified simulator also depends on how closely the traffic behavior during training represents what happens in the target environment.

\begin{table}[!t]
  \centering
  \footnotesize
  \renewcommand{\arraystretch}{1.08}
  \setlength{\tabcolsep}{4pt}
  \begin{tabular}{l|c|c|c}
    \hline
    \textbf{Method} & \textbf{Departures $\downarrow$}
      & \textbf{Episodes $\downarrow$} & \textbf{Per km $\downarrow$} \\
    \hline
    LCEM (Ensemble) & \(\underline{20}\) & \(\underline{15}\)
      & \(\underline{0.19}\) \\
    CaRL & 104 & 69 & 1.05 \\
    PDM-Lite & \(\mathbf{7}\) & \(\mathbf{7}\) & \(\mathbf{0.08}\) \\
    \hline
  \end{tabular}\par\vspace{6pt}
  \refstepcounter{table}\label{tab:lane-departures}
  \parbox{\columnwidth}{\footnotesize Table~\thetable:
  Lane departures on the custom dynamic benchmark.
  The Episodes column reports how many of the 108 runs per method
  had at least one lane departure.}
\end{table}

\newcommand{\caseframesfourver}[4]{%
  \includegraphics[width=0.244\linewidth]{#1}\hfill
  \includegraphics[width=0.244\linewidth]{#2}\hfill
  \includegraphics[width=0.244\linewidth]{#3}\hfill
  \includegraphics[width=0.244\linewidth]{#4}}

\begin{figure*}[!t]
  \centering
  \scriptsize
  \textbf{Town05, same bus and curve}\hfill Time \(\rightarrow\)\par
  \textbf{CaRL}\hfill 30.0, 34.6, 37.1, 39.7\,s\par
  \caseframesfourver{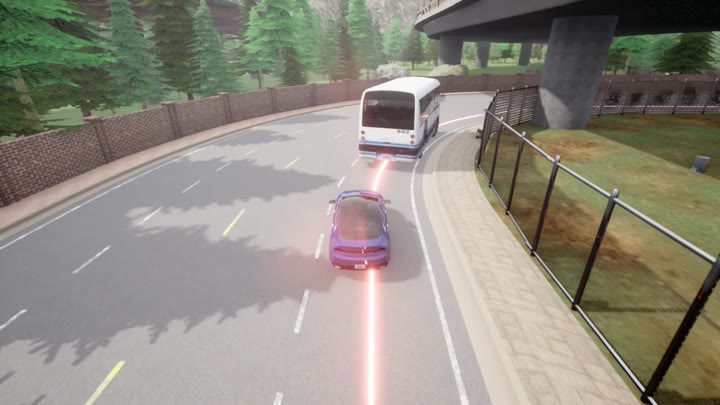}{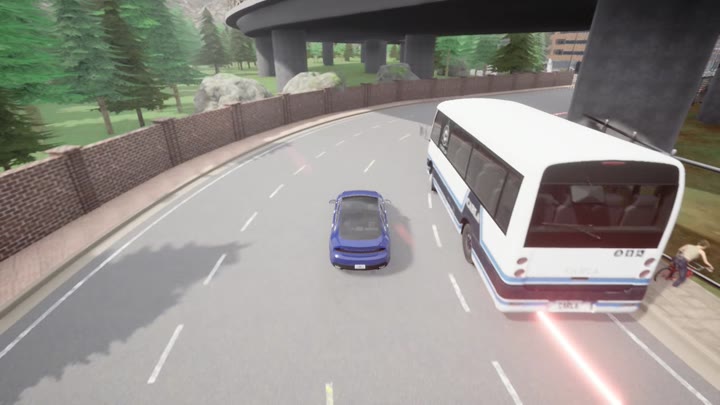}{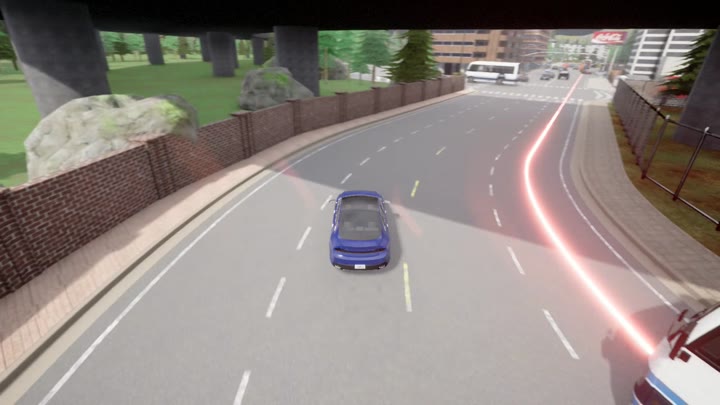}{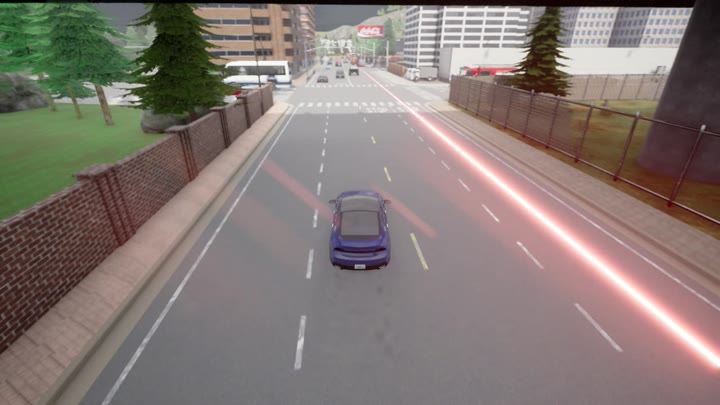}\par\vspace{2pt}
  \textbf{LCEM}\hfill 56.0, 68.0, 78.2, 104.5\,s\par
  \caseframesfourver{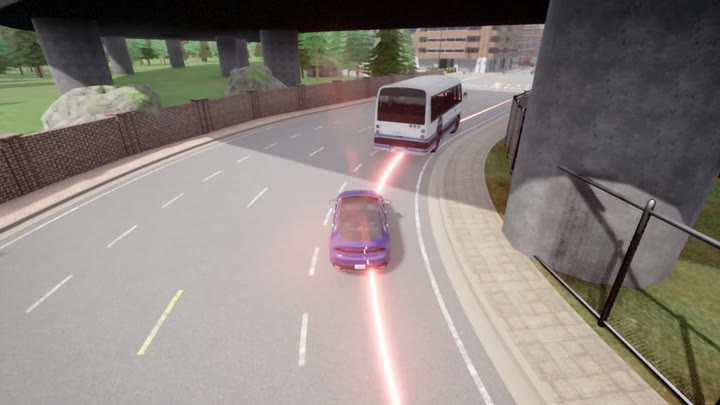}{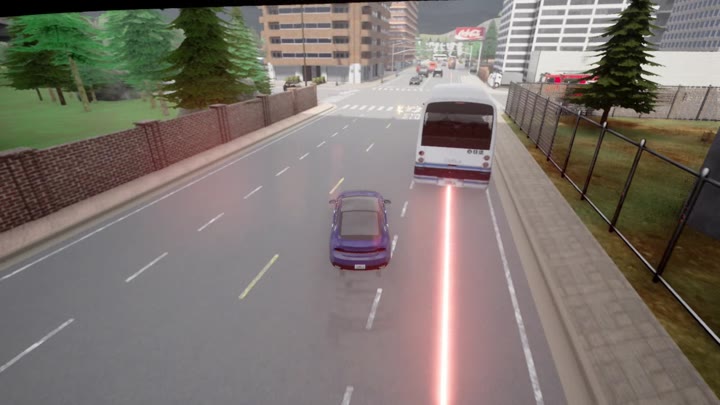}{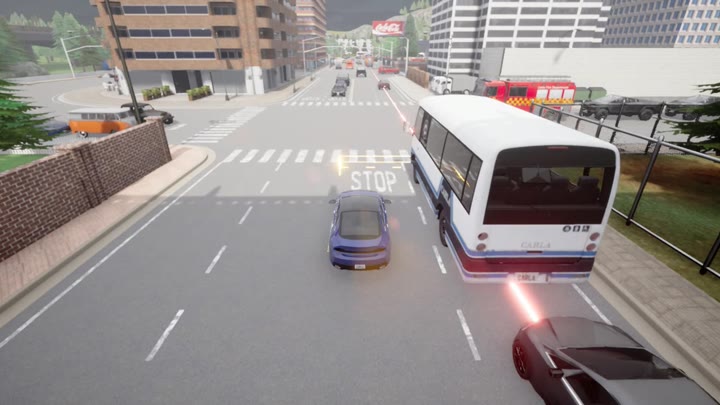}{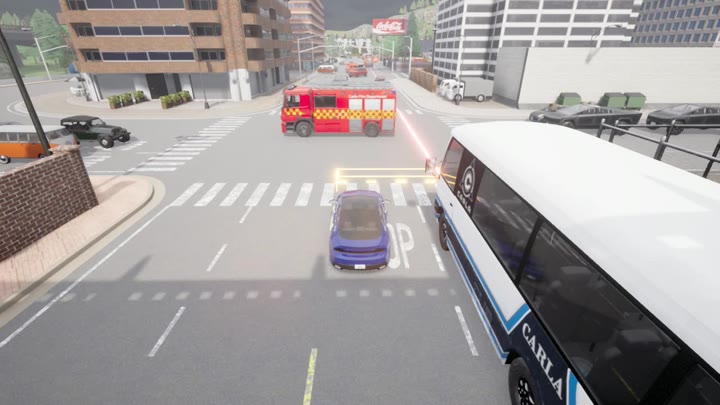}
  \caption{Overtaking a bus on a curve in Town05. CaRL passes through the
  opposing lane. LCEM follows the bus before passing in an adjacent lane
  with the same direction of travel. Frames show corresponding locations
  along the same route and repetition. The red line marks the route reference.}
  \label{fig:lane-bus-overtake-case}
\end{figure*}

\begin{figure*}[!t]
  \centering
  \scriptsize
  \textbf{Town05, same fire truck}\hfill Time \(\rightarrow\)\par
  \textbf{PDM-Lite}\hfill 109.9, 110.5, 111.5, 112.1\,s\par
  \caseframesfourver{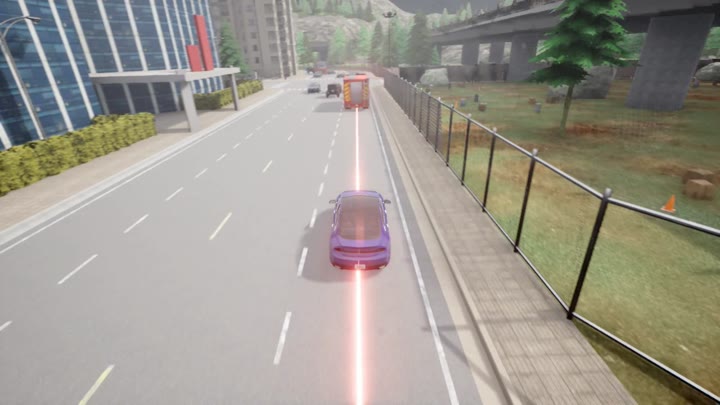}{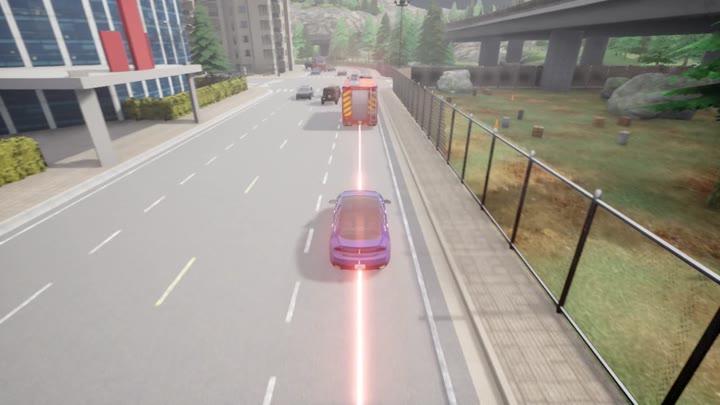}{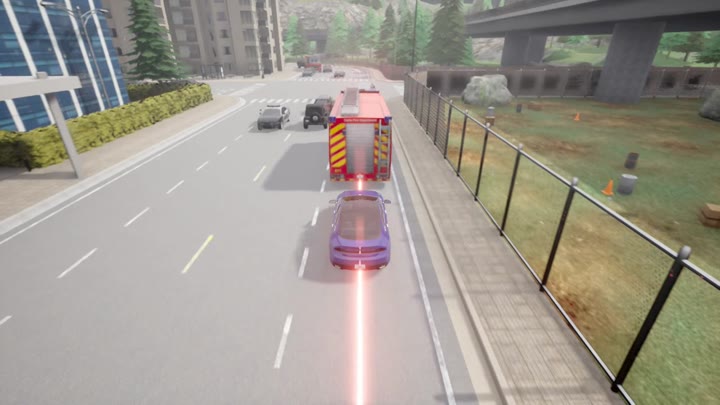}{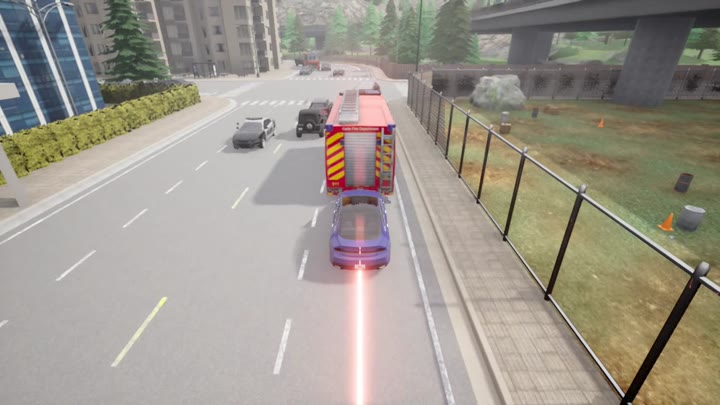}\par\vspace{2pt}
  \textbf{LCEM}\hfill 126.0, 146.0, 162.0, 174.0\,s\par
  \caseframesfourver{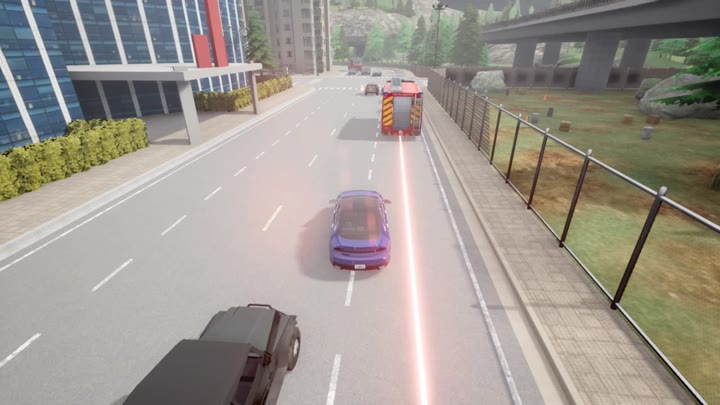}{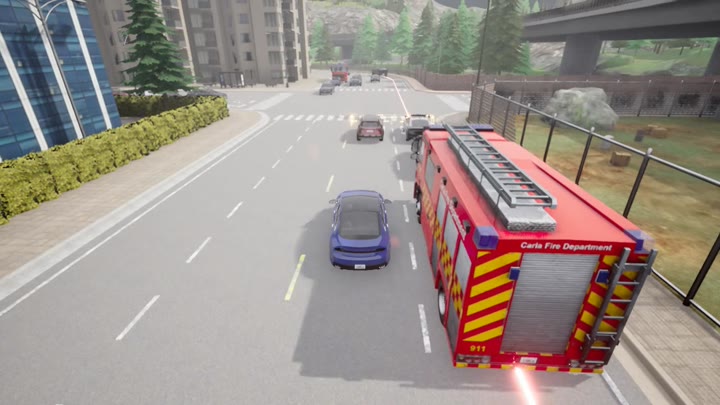}{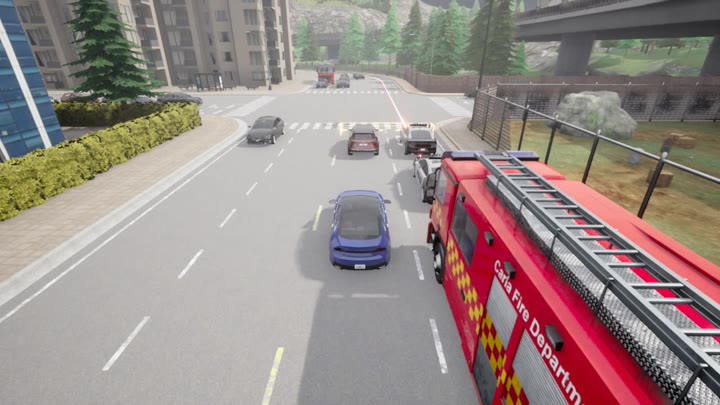}{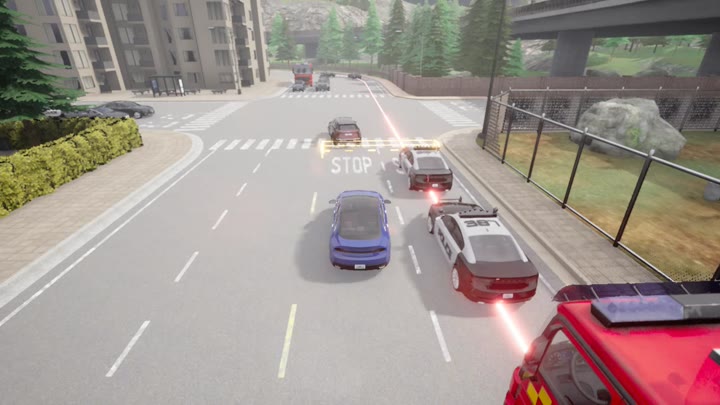}
  \caption{Fire-truck encounter in Town05. PDM-Lite hits the rear of the
  truck. LCEM overtakes in the adjacent lane. Frames show corresponding
  locations along the same route and repetition. The red line marks the
  route reference.}
  \label{fig:pdm-fire-truck-overtake}
\end{figure*}

\subsubsection{Overtaking and Lane Changes on the Custom Benchmarks}

In our Longest6 v2 evaluations, surrounding traffic generally moves faster, allowing the ego vehicle to make reasonable progress by following the vehicle ahead. However, the custom benchmarks demand more frequent overtaking and lane changes to maintain progress. In slow-moving traffic, the ego vehicle must find suitable opportunities to overtake, while in the static benchmark, it needs to navigate around parked vehicles blocking its route. A policy would have to coordinate its speed and lateral movement more in such traffic scenarios while remaining within the lanes permitted for its travel direction without colliding with other vehicles. 

Rather than learning every driving behavior directly from training data, LCEM learns the components that guide its trajectory optimizer. The optimizer then uses these learned components to search for suitable control sequences based on the current road layout and surrounding traffic. The observed overtakes illustrate how this search can select maneuvers suited to the current scene.

Fig.~\ref{fig:lane-bus-overtake-case} shows an example of such a scenario, where CaRL and LCEM encounter the same bus on a curved road. CaRL overtakes the bus using the opposing lane and continues driving beyond the center line. LCEM, on the other hand, initially follows the bus before moving into an adjacent lane that permits travel in the same direction, completing the overtake without crossing into opposing traffic. Table~\ref{tab:lane-departures} shows the large observed difference in lane departures between CaRL and LCEM in the custom dynamic benchmark. CaRL records 104 lane departures in 69 of the 108 episodes, compared with 20 departures in 15 episodes for LCEM, corresponding to 1.05 departures per kilometer for CaRL and 0.19 for LCEM.

Unlike LCEM, PDM-Lite uses hand-crafted rules to generate overtaking maneuvers safely within permissible lanes, hence achieving the lowest lane-departure rate in Table~\ref{tab:lane-departures}, with just 0.08 departures per kilometer. However, its vehicle-collision rate is higher than LCEM's, at 0.29 compared with 0.09 collisions per kilometer (Table~\ref{tab:dynamic-carl-results}). Fig.~\ref{fig:pdm-fire-truck-overtake} illustrates one such case, where PDM-Lite approaches a fire truck and collides with its rear. LCEM instead moves into the adjacent lane before reaching the truck and completes the overtake. Therefore, remaining within the permitted lanes alone is not enough; the policy must also make appropriate decisions about speed and lateral movement to know when to overtake safely and when not to.

Together, these results help to understand the role that policy structure may play in the transfer (\textbf{RQ3}). Unlike the other baselines, LCEM relies not only on behaviors learned during training but also on inference-time planning embedded in its policy pipeline. This may also help to reduce the amount of training experience needed to handle the different spatial relationships. Although our experiments do not isolate the effect of each component, the findings are consistent with our hypothesis that incorporating trajectory optimization into the policy can help it adapt to more complex driving situations, particularly when overtaking obstacles while staying within the permitted lanes.

\begin{figure}[!h]
  \centering
  \includegraphics[width=\columnwidth]{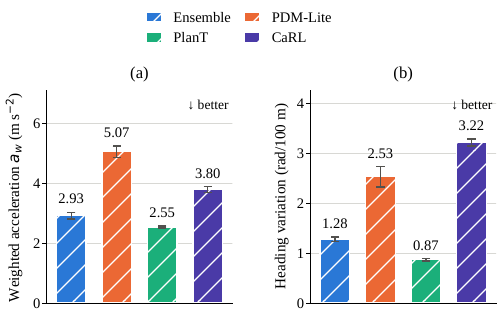}
  \caption{Motion smoothness across methods on the custom dynamic benchmark.
  (a) Weighted acceleration exposure $a_w$. (b) Heading variation per
  $100\,\mathrm{m}$ driven. Bars show means and error bars show population
  standard deviations across six sweeps.}
  \label{fig:dynamic-behavior}
\end{figure}

\section{Additional Results}
\subsection{Motion Smoothness Comparison}
\noindent We evaluate motion smoothness on the custom dynamic benchmark using
weighted acceleration exposure and heading variation per distance traveled.
Figs.~\ref{fig:dynamic-behavior} and~\ref{fig:configuration-comparison} use a
common $10\,\mathrm{Hz}$ analysis grid. LCEM telemetry is recorded at
$10\,\mathrm{Hz}$ and baseline telemetry at $20\,\mathrm{Hz}$.
We unwrap heading at the native rate and keep every other baseline sample
of speed, position, and heading, starting with the first.

\noindent The weighted acceleration exposure combines longitudinal and lateral accelerations while the vehicle is moving:
\begin{equation}
a_w
=
1.4
\sqrt{
\frac{
\sum_s N_s \left(r_{x,s}^{2}+r_{y,s}^{2}\right)
}{
\sum_s N_s
}
},
\label{eq:weighted-acceleration-v3}
\end{equation}

\noindent where $r_{x,s}$ and $r_{y,s}$ are the root-mean-square values of the
frequency-weighted longitudinal and lateral accelerations in segment $s$, and
$N_s$ is the number of samples in that segment. We clip accelerations to
$\pm 10\,\mathrm{m/s^2}$ and use contiguous segments of at least 64 samples
with speed above $0.1\,\mathrm{m/s}$ on the common grid. Before downsampling
each $20\,\mathrm{Hz}$ acceleration segment, we apply a centered 75-tap
Kaiser-windowed low-pass filter ($4.5\,\mathrm{Hz}$ cutoff, $\beta=5.65326$,
replicated endpoint padding). For each axis and segment, we remove the mean, apply
the ISO~2631-1:1997 horizontal weighting $W_d$ in the Fourier domain, and
zero bins above $4\,\mathrm{Hz}$.

We report heading variation in radians per $100\,\mathrm{m}$ as
$100\sum_{t\in\mathcal M}|\widetilde\psi_{t+1}-\widetilde\psi_t|/d_{\mathcal M}$,
where $\widetilde\psi_t$ is the unwrapped heading and $d_{\mathcal M}$ is
the planar distance in meters over consecutive-sample intervals $\mathcal M$
with both endpoint speeds above $0.1\,\mathrm{m/s}$. We compute heading
variation for $d_{\mathcal M}>1\,\mathrm{m}$ and $a_w$ for episodes with a
qualifying segment. We average valid episode values per sweep and report
the mean and population standard deviation of the six sweep means.

Fig.~\ref{fig:dynamic-behavior}(a) shows that LCEM records a weighted
acceleration exposure of $2.93\,\mathrm{m/s^2}$, compared with
$5.07\,\mathrm{m/s^2}$ for PDM-Lite and $3.80\,\mathrm{m/s^2}$ for CaRL.
LCEM also has lower heading variation than those two baselines, at
$1.28\,\mathrm{rad}/100\,\mathrm{m}$ compared with
$2.53\,\mathrm{rad}/100\,\mathrm{m}$ for PDM-Lite and
$3.22\,\mathrm{rad}/100\,\mathrm{m}$ for CaRL
(Fig.~\ref{fig:dynamic-behavior}(b)). LCEM ranks second to PlanT on both
motion measures and achieves higher route completion and clean success.

\begin{table}[!t]
  \centering
  \scriptsize
  \renewcommand{\arraystretch}{1.08}
  \setlength{\tabcolsep}{2pt}
  \begin{tabular}{l|c|c|c|c|c|c}
    \hline
    \textbf{LCEM policy} & \textbf{DS (\%) $\uparrow$} & \textbf{RC (\%) $\uparrow$}
      & \textbf{Ped $\downarrow$} & \textbf{Veh $\downarrow$}
      & \textbf{Clean (\%) $\uparrow$} & \textbf{Time (ms) $\downarrow$} \\
    \hline
    Ensemble & \bestbenchresult{77}{5} & \bestbenchresult{86}{3}
      & \textbf{0.00} & \textbf{0.09} & \textbf{60.19} & 21.41 \\
    Conservative & \benchresult{68}{4} & \benchresult{85}{6}
      & 0.02 & 0.50 & 45.37 & 14.86 \\
    Aggressive & \benchresult{62}{5} & \benchresult{80}{3}
      & 0.05 & 0.58 & 40.74 & \textbf{14.77} \\
    \hline
  \end{tabular}\par\vspace{6pt}
  \refstepcounter{table}\label{tab:ensemble-members}
  \parbox{\columnwidth}{\footnotesize Table~\thetable:
  LCEM ensemble and individual members on the custom dynamic benchmark.
  The ensemble has the highest clean success rate and the fewest vehicle
  collisions per kilometer, with a higher planner runtime than either
  individual member.}
\end{table}

\subsection{Performance of the Individual Ensemble Members}

\noindent Using the same routes and evaluations, we evaluate the Conservative and Aggressive members separately on the custom dynamic benchmark to better understand the benefits of the ensemble policy.

The ensemble achieves a driving score of $77 \pm 5$, compared with $68 \pm 4$ for the Conservative member and $62 \pm 5$ for the Aggressive member. Table~\ref{tab:ensemble-members} suggests that this improvement comes mainly from fewer driving infractions, with the ensemble recording only $0.09$ collisions per kilometer compared with $0.50$ and $0.58$ for the individual members, rather than a large increase in route progress, where the values are comparably close. A similar pattern appears in the clean success column, where the ensemble achieves a clean success rate of $60.19\%$, compared with $45.37\%$ and $40.74\%$.

\begin{figure}[!t]
  \centering
  \includegraphics[width=\columnwidth]{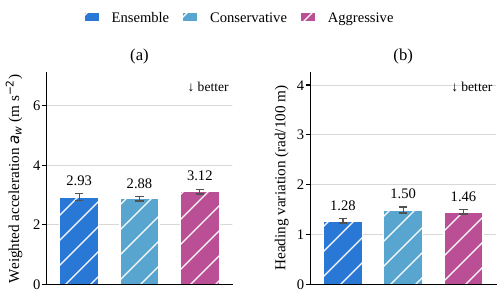}
  \caption{Motion smoothness of the LCEM ensemble and its individual members
  on the custom dynamic benchmark. Panels show (a) weighted acceleration
  exposure and (b) heading variation per $100\,\mathrm{m}$, with the same
  evaluation and error-bar conventions as Fig.~\ref{fig:dynamic-behavior}.}
  \label{fig:configuration-comparison}
\end{figure}

The ensemble maintains comparable weighted acceleration exposure while reducing heading variation (Fig.~\ref{fig:configuration-comparison}). Its exposure of $2.93\,\mathrm{m/s^2}$ is slightly above the Conservative member's $2.88\,\mathrm{m/s^2}$ and below the Aggressive member's $3.12\,\mathrm{m/s^2}$. It also achieves the lowest heading variation among the three, at $1.28\,\mathrm{rad}/100\,\mathrm{m}$.

However, the ensemble does not improve every aspect. Across the 108 evaluation episodes, it runs 24 red lights, compared with 12 for the Conservative member and 23 for the Aggressive member. It also requires more computational cost, taking $21.41$~ms per planning call, compared with approximately $15$~ms for each member.

Despite these limitations, both individual members achieve higher mean driving scores than PDM-Lite, the strongest baseline in this benchmark. Their vehicle-collision rates of $0.50$ and $0.58$ per kilometer are higher than those of PDM-Lite ($0.29$) and PlanT ($0.17$). This shows that even an individual LCEM policy can achieve competitive driving performance, while combining multiple members provides a substantial improvement in collision avoidance and overall driving score.

\subsection{Contribution of RL Fine-Tuning }
\label{sec:rl-effect}

\noindent The LCEM policy is built in three steps: two-stage IL
(Section~\ref{sec:il-v3}), RL fine-tuning of the residuals
(Section~\ref{sec:rl-v3}), and the policy ensemble
(Section~\ref{sec:reward-ensemble-v3}). To measure what each step adds, we
evaluate the three policy stages on all three benchmarks. The IL-only policy sets the
final layers of $\mathcal R_{z,\boldsymbol\phi_z}$,
$\mathcal R_{u,\boldsymbol\phi_u}$, and
$\mathcal R_{\mathrm{cost},\boldsymbol\phi_c}$ to zero, which recovers the
nominal policy of Appendix~\ref{app:network-sizes-v3}. The IL+RL
policy is a single policy fine-tuned from these nominal networks, without
the ensemble.
Tables~\ref{tab:stage-longest6}--\ref{tab:stage-static} report the results.

\begin{table}[!t]
  \centering
  \scriptsize
  \renewcommand{\arraystretch}{1.08}
  \setlength{\tabcolsep}{2pt}
  \begin{tabular}{l|c|c|c|c|c}
    \hline
    \textbf{Policy} & \textbf{DS (\%) $\uparrow$}
      & \textbf{RC (\%) $\uparrow$} & \textbf{Ped $\downarrow$}
      & \textbf{Veh $\downarrow$} & \textbf{MS $\downarrow$} \\
    \hline
    IL only & \benchresult{31}{1} & \benchresult{40}{3}
      & \(\mathbf{0.00}\) & \(\mathbf{0.17}\) & \(\mathbf{0.75}\) \\
    IL+RL (Conservative) & \benchresult{60}{4} & \benchresult{89}{1}
      & 0.01 & 0.36 & 1.34 \\
    IL+RL (Ensemble) & \bestbenchresult{61}{2} & \bestbenchresult{91}{2}
      & 0.03 & 0.35 & 1.35 \\
    \hline
  \end{tabular}\par\vspace{6pt}
  \refstepcounter{table}\label{tab:stage-longest6}
  \parbox{\columnwidth}{\footnotesize Table~\thetable:
  LCEM configurations on Longest6 v2. The comparison shows how RL
  fine-tuning and ensembling affect driving performance.}
\end{table}

\begin{table}[!t]
  \centering
  \scriptsize
  \renewcommand{\arraystretch}{1.08}
  \setlength{\tabcolsep}{2pt}
  \begin{tabular}{l|c|c|c|c|c}
    \hline
    \textbf{Policy} & \textbf{DS (\%) $\uparrow$}
      & \textbf{RC (\%) $\uparrow$} & \textbf{Ped $\downarrow$}
      & \textbf{Veh $\downarrow$} & \textbf{Clean (\%) $\uparrow$} \\
    \hline
    IL only & \benchresult{64}{3} & \benchresult{81}{7}
      & 0.06 & 0.43 & 27.78 \\
    IL+RL (Conservative) & \benchresult{68}{4}
      & \benchresult{85}{6} & 0.02 & 0.50 & 45.37 \\
    IL+RL (Ensemble) & \bestbenchresult{77}{5}
      & \bestbenchresult{86}{3} & \(\mathbf{0.00}\)
      & \(\mathbf{0.09}\) & \(\mathbf{60.19}\) \\
    \hline
  \end{tabular}\par\vspace{6pt}
  \refstepcounter{table}\label{tab:stage-dynamic}
  \parbox{\columnwidth}{\footnotesize Table~\thetable:
  LCEM configurations in slow-moving traffic on the custom dynamic benchmark.
  Clean success varies more across configurations than route completion.}
\end{table}

\begin{table}[!t]
  \centering
  \scriptsize
  \renewcommand{\arraystretch}{1.08}
  \setlength{\tabcolsep}{2pt}
  \begin{tabular}{l|c|c|c|c}
    \hline
    \textbf{Policy} & \textbf{DS (\%) $\uparrow$}
      & \textbf{RC (\%) $\uparrow$} & \textbf{Veh $\downarrow$}
      & \textbf{Clean (\%) $\uparrow$} \\
    \hline
    IL only & \benchresult{25}{3} & \benchresult{26}{3}
      & \(\mathbf{0.00}\) & 1.85 \\
    IL+RL (Conservative) & \benchresult{98}{2}
      & \benchresult{98}{2} & \(\mathbf{0.00}\)
      & \(\mathbf{92.59}\) \\
    IL+RL (Ensemble) & \bestbenchresult{99}{1}
      & \bestbenchresult{99}{1} & \(\mathbf{0.00}\) & 90.74 \\
    \hline
  \end{tabular}\par\vspace{6pt}
  \refstepcounter{table}\label{tab:stage-static}
  \parbox{\columnwidth}{\footnotesize Table~\thetable:
  LCEM configurations on the custom static benchmark with parked vehicles.
  RL fine-tuning substantially improves route completion, and the single
  fine-tuned policy achieves the highest clean success rate.}
\end{table}

\noindent\textbf{Longest6 v2.}
RL fine-tuning substantially improves this benchmark (Table~\ref{tab:stage-longest6}), nearly doubling the driving score. The IL-only policy reaches a DS of $31 \pm 1$ and an RC of $(40 \pm 3)\%$. The Conservative member alone raises the DS to $60 \pm 4$ and the RC to $(89 \pm 1)\%$, and it completes 82 routes. The ensemble only provides a little improvement, with a DS of $61 \pm 2$ and an RC of $(91 \pm 2)\%$. The IL-only policy has the lowest observed collision and minimum-speed rates, with substantially less route completion and exposure to later scenarios.

\noindent\textbf{Custom dynamic benchmark.}
In slow-moving traffic, the IL-only policy already scores close to the Conservative member (Table~\ref{tab:stage-dynamic}). Its DS is $64 \pm 3$, compared with $68 \pm 4$, and its RC is $81\%$, compared with $85\%$. However, a closer examination shows a subtle difference between IL-only and RL fine-tuning. For example, the IL-only policy drives outside the permitted lanes in $38.89\%$ of episodes, compared with $12.04\%$ for the Conservative member of the RL policy. Moreover, the clean success of the IL-only policy is $27.78\%$, compared with $45.37\%$ obtained after RL fine-tuning. The RL ensemble raises the DS to $77 \pm 5$ and clean success to $60.19\%$, while lowering the vehicle-collision rate to $0.09$ per kilometer.

\noindent\textbf{Custom static benchmark.}
RL fine-tuning gives the largest gain with parked vehicles (Table~\ref{tab:stage-static}). The IL-only policy mostly stops behind a parked vehicle and stays stopped, leading to timeouts; thus, its RC is only $26\%$. The IL+RL policy can go around the parked vehicles more and reaches a DS of $98 \pm 2$. The ensemble slightly increases DS to $99 \pm 1$ and RC from $98\%$ to $99\%$, while clean success decreases from 50 to 49 of 54 episodes. 

\begin{mdframed}[nobreak=true]
  These results show that RL fine-tuning provides most of the gain over IL on Longest6 v2 and the static benchmark, where it roughly doubles and nearly quadruples the DS, respectively. In slow-moving traffic, RL fine-tuning mainly improves lane keeping.   
\end{mdframed}


\noindent \subsection{Unstructured Policy Ablation}

\noindent To evaluate the contribution of LCEM’s planning structure to zero-shot transfer (\textbf{RQ3}), we compare the LCEM policy (conservative member) with a baseline without the differentiable CEM-embedded policy structure.
This baseline replaces the CEM search with the uniform average of generated control sequences.
The baseline uses the same imitation-learned trajectory representation and latent and control residual networks as the Conservative LCEM policy.
This ablation evaluates whether learned candidate generation and residual control adaptation are sufficient for transfer to CARLA without cost-guided trajectory search.

\begin{figure*}[!
  t] \centering \includegraphics[width=\textwidth]{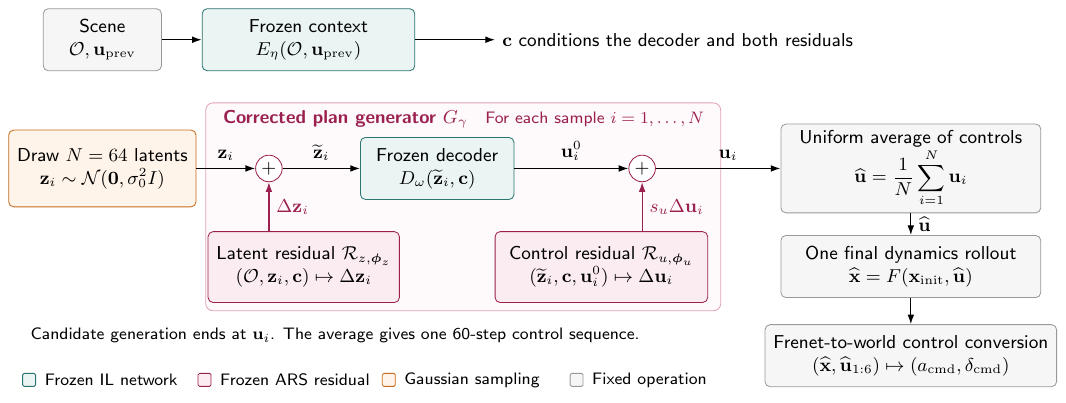}
  \caption{Inference pipeline of the unstructured policy. The averaging block
  combines the candidate control sequences before a single dynamics rollout.
  Teal and purple mark the frozen networks trained with IL and ARS, respectively.}
  \label{fig:unstructured-sample-average} \end{figure*}

As illustrated in Fig.~\ref{fig:unstructured-sample-average}, the baseline method computes a scene context $\mathbf c$ for each decision, and samples $N=64$ Gaussian variables from the latent distribution.
For each sample, conditioned on $\mathbf c$, we add the latent residual, apply the trajectory decoder (frozen during training), and apply the control residual, resulting in a 60-step control sequence.
These sequences are then averaged uniformly to compute $\widehat{\mathbf u}$, without using a cost function to rank the candidates or iteratively refine the sampling distribution.
Finally, we apply a single dynamics rollout to the average control sequence to compute the trajectory required for Frenet-to-world control conversion.

We initialize the scene encoder and trajectory decoder from the IL checkpoint from Stage 1 CVAE (see Section~\ref{sec:il-v3} and Fig.~\ref{fig:il-two-stage-v3}(a)), and keep them frozen.
We then only train the latent and control residual networks using ARS.
We run ARS training for 100{,}000 iterations on the straight road simulator.
We use the same uniform averaging operation as in training and evaluation for both policies.
Finally, we evaluate the two policies on Longest6 v2 using the same routes, traffic seeds, and scoring procedures.

Removing CEM search significantly reduces transfer performance (Table~\ref{tab:unstructured-longest6}).
The mean driving score drops from 60 to 8, and the mean route completion from 89\% to 14\%.
The unstructured baseline times out on 103 out of 108 evaluation episodes and has a mean of 3.13 vehicle collisions per kilometer, versus 0.36 for the Conservative LCEM policy.
We thus observe that LCEM significantly increases route completion while reducing vehicle collisions per kilometer.

Both policies are trained in the simplified environment and use the same imitation-learned trajectory representation.
The pronounced difference in performance indicates that LCEM’s cost-guided search is a material contributor to its ability to transfer to CARLA; in this ablation, learned trajectory generation and RL residual adaptation are not sufficient to recover the full planner's performance.
This supports the conclusion that explicit trajectory optimization embedded within the neural policy pipeline contributes to generalization beyond the training environment.

\begin{table}[!t]
  \centering
  \scriptsize
  \renewcommand{\arraystretch}{1.08}
  \setlength{\tabcolsep}{2pt}
  \begin{tabular}{l|c|c|c|c|c}
    \hline
    \textbf{Policy}
      & \textbf{DS (\%) $\uparrow$}
      & \textbf{RC (\%) $\uparrow$}
      & \textbf{Ped $\downarrow$}
      & \textbf{Veh $\downarrow$}
      & \textbf{MS $\downarrow$} \\
    \hline
    LCEM (Conservative)
      & \bestbenchresult{60}{4}
      & \bestbenchresult{89}{1}
      & \(\mathbf{0.01}\)
      & \(\mathbf{0.36}\)
      & 1.34 \\
    Unstructured
      & \benchresult{8}{0}
      & \benchresult{14}{0}
      & 0.12
      & 3.13
      & \(\mathbf{0.44}\) \\
    \hline
  \end{tabular}\par\vspace{6pt}
  \refstepcounter{table}\label{tab:unstructured-longest6}
  \parbox{\columnwidth}{\footnotesize Table~\thetable:
  Unstructured policy ablation on Longest6 v2.
  The comparison pairs the Conservative LCEM planner with the separately
  trained averaging policy. Both policies use the same routes, traffic seeds,
  and scoring.}
\end{table}

\subsection{Simulator Throughput}
\label{sec:simulator-throughput}
\noindent In our training approach, efficient parallel simulation is key, as each iteration of ARS requires evaluating hundreds of different perturbed policies. To evaluate the scalability of our lightweight training environment, we benchmark our JAX simulator on a single NVIDIA RTX 5090 GPU, running batches of 1, 32, 128, 512, and 1,024 parallel environments. Each environment runs for 500 scheduled steps at 10 Hz, corresponding to 50 seconds of simulated driving.

We isolate simulator execution time by precomputing the control sequences for all environments with a fixed LCEM policy and replaying them from the corresponding initial states. The deterministic simulator reproduces the original trajectories under these commands. We report the median runtime over 5 repetitions after JIT warm-up, excluding the time for policy inference and environment resets. We compute the aggregate throughput as the total number of scheduled environment steps in the batch divided by the runtime.

\begin{figure}[!t]
  \centering
  \includegraphics[width=\columnwidth]{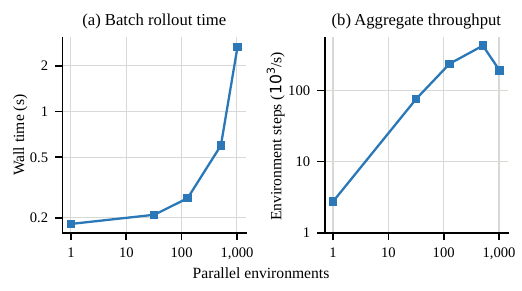}
  \caption{Simulator throughput on one RTX~5090 while replaying precomputed
  controls. (a) Wall time per batch of 500-step rollouts. (b) Aggregate
  environment steps per second. Both panels use logarithmic axes.}
  \label{fig:simulator-throughput}
\end{figure}

As shown in Fig. \ref{fig:simulator-throughput}, simulator throughput increases with the number of parallel environments up to 512, reaching a maximum of 428,000 environment steps/s. This is the same batch size we use to train ARS, advancing 256,000 total steps in just 0.60 seconds. Running 1,024 environments in parallel increases the runtime to 2.68 seconds, reducing throughput to 191,000 steps/s. Thus, running 512 parallel environments achieves the highest throughput among the configurations we tested. Overall, we can advance a batch of environments matching our ARS training configuration in well under a second, providing an efficient simulation component for parallel policy evaluation on a single GPU.

\section{Conclusion}
\label{sec:conclusion}

LCEM combines a learned trajectory representation and cost model with CEM
search and uses ARS to fine-tune the planner's residual networks. Trained in
a lightweight simulator with straight roads, LCEM transferred to CARLA
without further training. It achieved the highest driving scores among the
evaluated methods on the custom benchmarks with slow-moving traffic and
parked vehicles. On Longest6 v2, LCEM scored 61 with 91\% route completion.
Smoothing the reference lines and tapering the planning corridor increased
the driving score to 68 and route completion to 98\%.

A limitation of the approach is that it is sensitive to abrupt changes in reference geometry and can
struggle when surrounding vehicles react differently from those in training.
It also relies on privileged scene information, leaving its robustness to
perception errors open. Future work will improve the mapping of planned
trajectories onto curved roads, broaden the range of traffic responses in the
lightweight simulator, and evaluate the policy with scene estimates from
perception.

\appendices
\section{CEM Planning Costs}
\label{app:cem-costs-v3}

This appendix provides a detailed description of the planning objective in \eqref{eq:objective-v3}, which the CEM uses to evaluate every candidate plan. We begin by stating the objective, then define its eight cost terms, and finally describe how the scene context sets their weights and parameters. 

\subsection{Objective}

A candidate plan consists of the controls $\mathbf{u}_k$ and the predicted
states $\mathbf{x}_{k+1}$, for $k=0,\ldots,H-1$. The states are obtained by
rolling out the controls through the kinematic bicycle model $\mathbf{f}$ of
Section~\ref{sec:struct_policy},
$\mathbf{x}_{k+1}=\mathbf{f}(\mathbf{x}_k,\mathbf{u}_k)$, from the current
state $\mathbf{x}_0=\mathbf{x}_{\mathrm{init}}$, as in \eqref{eq:candidate-rollout-v3}. Here
$\mathbf{u}_k=(a_k,\delta_k)^\top$ and
$\mathbf{x}_k=(x_k,y_k,\psi_k,v_k)^\top$. The cost of a plan is the weighted
sum
\begin{equation}
J=\mathbf w^\top\pmb{\mathcal{C}}=\sum_{l=1}^{8}w_lC_l,
\label{eq:appendix-cem-objective-v3}
\end{equation}
where $\pmb{\mathcal{C}}$ stacks the eight cost terms $C_l$, indexed by $l$ in
the order of Table~\ref{tab:appendix-cem-terms-v3}. Every term is an average
over the horizon rather than a sum.

\begin{table}[!ht]
  \centering
  \caption{Planning cost terms in the order used in $\mathbf w$ and
  $\pmb{\mathcal{C}}$. The last column gives each term's minimum nominal weight.}
  \label{tab:appendix-cem-terms-v3}
  \footnotesize
  \setlength{\tabcolsep}{4pt}
  \renewcommand{\arraystretch}{1.15}
  \begin{tabular}{@{}llcc@{}}
    \hline
    Term & Discourages & Eq. & $w_{\min}$ \\
    \hline
    $C_{\mathrm{lane}}$ & Leaving the permitted corridor
      & \eqref{eq:appendix-cem-lane-v3} & 10 \\
    $C_{\mathrm{coll}}$ & Overlapping a predicted actor
      & \eqref{eq:appendix-cem-collision-v3} & 20 \\
    $C_{\mathrm{ctrl}}$ & Large control commands
      & \eqref{eq:appendix-cem-control-v3} & 0 \\
    $C_{\Delta\mathrm{ctrl}}$ & Abrupt control changes
      & \eqref{eq:appendix-cem-control-rate-v3} & 0 \\
    $C_{\mathrm{speed}}$ & Missing the target speed
      & \eqref{eq:appendix-cem-speed-v3} & 0 \\
    $C_{\mathrm{center}}$ & Drifting from the corridor center
      & \eqref{eq:appendix-cem-center-v3} & 0 \\
    $C_{\mathrm{progress}}$ & Making little forward progress
      & \eqref{eq:appendix-cem-progress-v3} & 0 \\
    $C_{\mathrm{limit}}$ & Exceeding the speed limit
      & \eqref{eq:appendix-cem-speed-limit-v3} & 0 \\
    \hline
  \end{tabular}
\end{table}

\subsection{Safety Costs}

The two safety costs are the lane cost $C_{\mathrm{lane}}$ and the collision
cost $C_{\mathrm{coll}}$. They measure violations differently but share the
same soft barrier. At each step $k$, we calculate a violation amount $\xi_k\geq0$ for each cost, which measures how far the plan is past a
safety limit and is zero when the limit is respected. Both costs then pass
$\xi_k$ through the soft barrier
\begin{equation}
b(\xi)=\tau_{\mathrm b}\operatorname{softplus}\!\left(
\frac{\xi}{\tau_{\mathrm b}}\right),
\qquad
\operatorname{softplus}(\xi)=\ln(1+e^{\xi}),
\label{eq:appendix-cem-barrier-v3}
\end{equation}
and average $b(\xi_k)$ over the horizon to obtain the cost.
A step without violation contributes only the constant $b(0)=\tau_{\mathrm b}\ln 2$; hence the safety costs are flat while the plan is safe. Once a safety limit is violated, $b(\xi)$ increases with the size of the violation. The learned softness $\tau_{\mathrm b}>0$ sets how quickly this happens, with smaller values producing a sharper barrier.

\noindent\textbf{Lane cost.}
We call the drivable road band around the ego vehicle, which may span several
lanes, the corridor. Let $y_{\min}$ and $y_{\max}$ be its lateral bounds,
$W_{\mathrm{ego}}$ the ego-vehicle width, and $m_{\mathrm{lane}}$ the learned
lane margin. The lane cost uses a heading-independent approximation of the
ego footprint. We shrink each corridor edge by half the ego width plus the
learned margin to obtain the bounds for the ego center:
\begin{equation}
\underline y=y_{\min}+\frac{W_{\mathrm{ego}}}{2}+m_{\mathrm{lane}},
\qquad
\overline y=y_{\max}-\frac{W_{\mathrm{ego}}}{2}-m_{\mathrm{lane}}.
\label{eq:appendix-cem-lane-bounds-v3}
\end{equation}
The learned margin is capped at $1.2\,\mathrm{m}$ independently of the
corridor width. The resulting interval is nonempty only if
$y_{\max}-y_{\min}\geq W_{\mathrm{ego}}+2m_{\mathrm{lane}}$.
The violation at step $k$ is the distance past these limits, which is zero
inside the interval, and it gives the lane cost:
\begin{align}
\xi^{\mathrm{lane}}_k&=\max(\underline y-y_k,0)+\max(y_k-\overline y,0),\notag\\
C_{\mathrm{lane}}&=\frac{1}{H}\sum_{k=1}^{H}b\!\left(\xi^{\mathrm{lane}}_k\right).
\label{eq:appendix-cem-lane-v3}
\end{align}

\noindent\textbf{Collision cost.}
Each tracked actor $n$ is propagated at its observed constant velocity, with
its heading $\psi_n$ held fixed, which gives its predicted position
$(x_{kn},y_{kn})$ at step $k$. The displacement between the ego vehicle and the
$n$-th actor is then rotated into the heading-aligned frame of that actor:
\begin{align}
\Delta x_{kn}&=\cos\psi_n\,(x_k-x_{kn})+\sin\psi_n\,(y_k-y_{kn}),\notag\\
\Delta y_{kn}&=-\sin\psi_n\,(x_k-x_{kn})+\cos\psi_n\,(y_k-y_{kn}).
\label{eq:appendix-cem-displacement-v3}
\end{align}

Here, $\Delta x_{kn}$ measures the separation between the vehicles along the actor's heading, while $\Delta y_{kn}$ measures the separation perpendicular to it. For the collision check, we approximate both vehicles as rectangles aligned with the actor's heading, using $(L_{\mathrm{ego}}, W_{\mathrm{ego}})$ for the ego vehicle's length and width and $(L_n, W_n)$ for those of the $n$-th actor. This simplifies the collision check since only the actor's heading is considered, although the approximation becomes less accurate when the two vehicles have different orientations. Including the learned obstacle margin $m_{\mathrm{obs}}$, we calculate the overlap along each axis as

\begin{align}
d^x_{kn}&=\tfrac12(L_{\mathrm{ego}}+L_n)+m_{\mathrm{obs}}
-\lvert\Delta x_{kn}\rvert,\notag\\
d^y_{kn}&=\tfrac12(W_{\mathrm{ego}}+W_n)+m_{\mathrm{obs}}
-\lvert\Delta y_{kn}\rvert,\notag\\
d_{kn}&=\min(d^x_{kn},d^y_{kn}).
\label{eq:appendix-cem-overlap-v3}
\end{align}
A violation requires overlap along both axes, so $d_{kn}>0$ exactly when the
ego vehicle comes within the margin of the $n$-th actor along both axes, and
its value is the depth of the violation. The planner uses a fixed array size for the actors, so the mask $p_{kn}\in\{0,1\}$ is one for real actors and
zero for empty slots, which keeps those slots from acting as obstacles. The
violation at step $k$ is the deepest overlap among the real actors, and it
gives the collision cost:
\begin{align}
\xi^{\mathrm{coll}}_k&=\max_n\,p_{kn}\max(d_{kn},0),\notag\\
C_{\mathrm{coll}}&=\frac{1}{H}\sum_{k=1}^{H}b\!\left(\xi^{\mathrm{coll}}_k\right).
\label{eq:appendix-cem-collision-v3}
\end{align}

\subsection{Comfort Costs}

The comfort costs penalize large commands and abrupt command changes:
\begin{align}
C_{\mathrm{ctrl}}&=\frac{1}{H}\sum_{k=0}^{H-1}
\left[
\left(\frac{a_k}{a_{\max}}\right)^2+
\left(\frac{\delta_k}{\delta_{\max}}\right)^2
\right],\label{eq:appendix-cem-control-v3}\\
C_{\Delta\mathrm{ctrl}}&=\frac{1}{2(H-1)}\sum_{k=1}^{H-1}
\left\lVert\mathbf{u}_k-\mathbf{u}_{k-1}\right\rVert_2^2,
\label{eq:appendix-cem-control-rate-v3}
\end{align}
where $a_{\max}$ and $\delta_{\max}$ are the acceleration and steering limits.
The term \eqref{eq:appendix-cem-control-rate-v3} uses the raw differences between control commands, with its factor of two averaging over the two control channels.

\subsection{Motion Costs}

The motion costs shape the speed, lateral position, and forward progress of
the plan. Each error is divided by a fixed scale, with
$v_{\mathrm{scale}}=30$~m/s, $y_{\mathrm{scale}}=10$~m, and
$x_{\mathrm{scale}}=100$~m:
\begin{align}
C_{\mathrm{speed}}&=\frac{1}{H}\sum_{k=1}^{H}
\left(\frac{v_k-v_{\mathrm{tgt}}}{v_{\mathrm{scale}}}\right)^2,
\label{eq:appendix-cem-speed-v3}\\
C_{\mathrm{center}}&=\frac{1}{H}\sum_{k=1}^{H}
\left(\frac{y_k-y_{\mathrm{mid}}}{y_{\mathrm{scale}}}\right)^2,
\label{eq:appendix-cem-center-v3}\\
C_{\mathrm{progress}}&=-\frac{1}{H}\sum_{k=1}^{H}
\frac{x_k-x_0}{x_{\mathrm{scale}}},
\label{eq:appendix-cem-progress-v3}\\
C_{\mathrm{limit}}&=\frac{1}{H}\sum_{k=1}^{H}
\left(\frac{\max(v_k-v_{\mathrm{lim}},0)}
{v_{\mathrm{scale}}}\right)^2,
\label{eq:appendix-cem-speed-limit-v3}
\end{align}
where $v_{\mathrm{tgt}}$ is the learned target speed,
$y_{\mathrm{mid}}=\tfrac12(y_{\min}+y_{\max})$ is the midpoint of the corridor
bounds in \eqref{eq:appendix-cem-lane-bounds-v3}, $x_0$ is the current
longitudinal position, and $v_{\mathrm{lim}}=30$~m/s is a fixed planner speed
limit. The negative sign in $C_{\mathrm{progress}}$ encourages forward movement by reducing $J$. Since the corridor may span several lanes, $y_{\mathrm{mid}}$ is
not generally a lane center, and with an even number of lanes it lies on a
lane marking. The Conservative policy turns off the corridor-center cost,
whereas the Aggressive policy uses it. Other variants are evaluated with the
cost enabled or disabled.

\subsection{Context-Conditioned Weights and Parameters}

The weights $\mathbf w$ and parameters
$\boldsymbol\theta=(m_{\mathrm{obs}},m_{\mathrm{lane}},\tau_{\mathrm b},
v_{\mathrm{tgt}})$ are not fixed. They depend on the scene through the maps
in \eqref{eq:nominal-cost-map-v3} and \eqref{eq:full-cost-map-v3}.

\noindent\textbf{Nominal outputs.}
The nominal cost model $C_\beta$ in \eqref{eq:nominal-cost-map-v3} first maps
the context to the logits
$(\mathbf q_w,q_{\mathrm{obs}},q_{\mathrm{lane}},q_\tau,q_v)$, with
$\mathbf q_w\in\mathbb R^8$, and then converts them to
$(\mathbf w^0,\boldsymbol\theta^0)$. The nominal weights are
\begin{equation}
\mathbf w^0=\mathbf w_{\min}+100\,\operatorname{softmax}(\mathbf q_w),
\label{eq:appendix-cem-weights-v3}
\end{equation}
where $\mathbf w_{\min}$ collects the minimum weights in
Table~\ref{tab:appendix-cem-terms-v3}. The softmax divides a fixed budget of
100 among the eight terms, while the minimum weights keep the two safety
costs active in the nominal model. The nominal parameters
$\boldsymbol\theta^0$ are bounded with the logistic function $\sigma(\cdot)$,
as listed in Table~\ref{tab:appendix-cem-parameters-v3}.

\begin{table}[!ht]
  \centering
  \caption{Nominal cost parameters and their ranges.}
  \label{tab:appendix-cem-parameters-v3}
  \footnotesize
  \setlength{\tabcolsep}{4pt}
  \renewcommand{\arraystretch}{1.15}
  \begin{tabular}{@{}llc@{}}
    \hline
    Parameter & Nominal value & Range \\
    \hline
    Obstacle margin (m)
      & $m^0_{\mathrm{obs}}=0.1+1.9\,\sigma(q_{\mathrm{obs}})$
      & $[0.1,\,2.0]$ \\
    Lane margin (m)
      & $m^0_{\mathrm{lane}}=1.2\,\sigma(q_{\mathrm{lane}})$
      & $[0,\,1.2]$ \\
    Barrier softness (m)
      & $\tau^0_{\mathrm b}=0.05+0.70\,\sigma(q_\tau)$
      & $[0.05,\,0.75]$ \\
    Target speed (m/s)
      & $v^0_{\mathrm{tgt}}=30\,\sigma(q_v)$
      & $[0,\,30]$ \\
    \hline
  \end{tabular}
\end{table}

\noindent\textbf{Residual adjustment.}
We now give the explicit form of the fixed map $\operatorname{CostAdj}$ in
\eqref{eq:full-cost-map-v3}, which applies the residuals
$(\mathbf r_w,\mathbf r_\theta)$. It scales the weights multiplicatively and
shifts the parameter logits before reapplying the maps of
Table~\ref{tab:appendix-cem-parameters-v3}:
\begin{align}
\mathbf w&=\mathbf w^0\odot\exp(s_w\mathbf r_w),
\label{eq:appendix-cem-weight-adjust-v3}\\
\boldsymbol\theta&=\boldsymbol\theta_{\min}
+(\boldsymbol\theta_{\max}-\boldsymbol\theta_{\min})\odot
\sigma(\mathbf q_\theta+s_\theta\mathbf r_\theta).
\label{eq:appendix-cem-parameter-adjust-v3}
\end{align}
Here $\odot$ is the elementwise product, and $\exp(\cdot)$ and $\sigma(\cdot)$
act elementwise. The vector
$\mathbf q_\theta=(q_{\mathrm{obs}},q_{\mathrm{lane}},q_\tau,q_v)$ collects the
nominal parameter logits, and $\boldsymbol\theta_{\min}$ and $\boldsymbol\theta_{\max}$
collect the range limits in Table~\ref{tab:appendix-cem-parameters-v3}.
$\operatorname{CostAdj}$ recovers the logits from $\boldsymbol\theta^0$ by rescaling each nominal parameter to its unit interval, clipping it to $[10^{-5},1-10^{-5}]$, and applying the logit.
The fixed scales default to
$s_w=s_\theta=0.25$. Because the exponential is positive and the
logistic maps are bounded, the adjusted weights stay positive. However, they
may fall below $\mathbf w_{\min}$, and the adjusted parameters stay within
their ranges.
\section{Progress Reward and Smoothness Penalty}
\label{app:reward-components-v3}

This appendix describes the base progress reward and the smoothness penalty used during the ARS training. Their weights can vary between training runs, depending on the policy being trained. The function $\operatorname{clip}(\cdot,0,1)$ restricts its argument to the interval $[0,1]$.

\subsection{Base Progress Reward}

The progress reward encourages the ego vehicle to make progress along the route while maintaining a suitable heading and position within the lane. At each reward step $t$, let $v_t$ be the ego speed, $\Delta\psi_t$ its heading error relative to the road, and $d_t$ its distance from the nearest open forward-lane center. The forward speed component along the road is given by $v_t^{\parallel}=v_t\cos\Delta\psi_t$. Using this, we can express base progress reward as

\begin{equation}
r_{\mathrm{prog},t}^{\mathrm{base}}
=w_{\mathrm{prog}}
\operatorname{clip}\!\left(\frac{v_t^{\parallel}}{v_{\mathrm{ref}}},0,1\right)
g_t,
\label{eq:appendix-progress-v3}
\end{equation}

where $w_{\mathrm{prog}}\geq0$ is the reward coefficient and $v_{\mathrm{ref}}>0$ is the forward speed reference value. 

The alignment factor $g_t$ controls how much the vehicle's position and heading affect the progress reward. It equals 1 when the vehicle is at the lane center and the heading error is zero, and decreases toward $g_{\min}\in[0,1]$ as the vehicle moves away from the lane center or its heading error increases. This lower bound allows the vehicle to retain some progress reward during lane changes, even when it is temporarily away from the lane center. We define the factor as

\begin{equation}
g_t=g_{\min}+(1-g_{\min})
\exp\!\left[-\frac12\left(
\frac{d_t^2}{\sigma_d^2}+\frac{\Delta\psi_t^2}{\sigma_\psi^2}
\right)\right].
\label{eq:appendix-progress-gate-v3}
\end{equation}

The positive parameters $\sigma_d$ and $\sigma_\psi$ control sensitivity to lane-center distance and heading error, respectively. The forward speed reward increases as the vehicle moves faster along the road, but it stops increasing when $v_t^{\parallel}$ reaches $v_{\mathrm{ref}}$. 

\subsection{Smoothness Penalty}
\noindent Let $a_t$ and $\delta_t$ be the executed acceleration and steering commands at reward step $t$, with $\Delta a_t=a_t-a_{t-1}$ and $\Delta\delta_t=\delta_t-\delta_{t-1}$.
The smoothness penalty is


\begin{equation}
p_{\mathrm{smooth},t} = \rho_t \left( w_{\Delta a}\frac{\Delta a_t^2}{a_{\mathrm{scale}}^2} + w_{\Delta\delta}\frac{\Delta\delta_t^2}{\delta_{\mathrm{scale}}^2} + w_\delta\frac{\delta_t^2}{\delta_{\mathrm{scale}}^2} \right),
\label{eq:appendix-smoothness-v3}
\end{equation}

\noindent where all three weights are nonnegative and $a_{\mathrm{scale}}>0$ and
$\delta_{\mathrm{scale}}>0$ are used to normalize the control values. The first two terms penalize large changes between consecutive controls, and the third penalizes large steering commands.

The factor $\rho_t$ reduces the penalty at low forward speed:
\begin{equation}
\rho_t=\operatorname{clip}\!\left(
\frac{v_t^{\parallel}-v_{\mathrm{low}}}
{v_{\mathrm{high}}-v_{\mathrm{low}}},0,1\right),
\label{eq:appendix-smoothness-ramp-v3}
\end{equation}
where $v_{\mathrm{high}}>v_{\mathrm{low}}$. The penalty is zero below the lower speed and reaches full strength at the upper speed. The per-step smoothness penalties and base progress rewards are summed over the episode to obtain their episode contributions.

\subsection{Reward Weights}

Table~\ref{tab:appendix-reward-weights-v3} summarizes the reward coefficients and full penalty values for representative Conservative and Aggressive policies. The progress and smoothness rows correspond to the defaults used in the training as defined in \eqref{eq:appendix-progress-v3} and \eqref{eq:appendix-smoothness-v3}. The passing reward includes a bonus for passing another vehicle with adequate clearance and another for a completed overtake. The Aggressive penalty entries are half the Conservative values. Penalty entries are positive magnitudes subtracted for each collision or off-road violation. For the Conservative policy, the penalties are gradually increased from a lower value to the values shown in the table. 

\begin{table}[!ht]
  \centering
  \caption{Reward weights and full penalty magnitudes for the Conservative
  and Aggressive policies.}
  \label{tab:appendix-reward-weights-v3}
  \footnotesize
  \setlength{\tabcolsep}{3pt}
  \renewcommand{\arraystretch}{1.15}
  \begin{tabular}{@{}lcc@{}}
    \hline
    Coefficient / penalty & Conservative & Aggressive \\
    \hline
    Progress, $w_{\mathrm{prog}}$ & 12 & 20 \\
    Passing bonus (per step) & 1.0 & 1.0 \\
    Completed overtake bonus & 6.0 & 6.0 \\
    Acceleration change, $w_{\Delta a}$ & 0.02 & 0.02 \\
    Steering change, $w_{\Delta\delta}$ & 0.04 & 0.05 \\
    Steering magnitude, $w_\delta$ & 0.015 & 0.03 \\
    \hline
    Collision penalty & 5000 & 2500 \\
    Off-road violation penalty & 5000 & 2500 \\
    \hline
  \end{tabular}
\end{table}
\subsection{Reward Parameters}

Table~\ref{tab:appendix-reward-parameters-v3} shows the base progress and smoothness parameters for the same representative policies.

\begin{table}[!ht]
  \centering
  \caption{Parameters of the progress and smoothness reward terms.}
  \label{tab:appendix-reward-parameters-v3}
  \footnotesize
  \setlength{\tabcolsep}{3pt}
  \renewcommand{\arraystretch}{1.15}
  \begin{tabular}{@{}lcc@{}}
    \hline
    Parameter & Conservative & Aggressive \\
    \hline
    Reference speed, $v_{\mathrm{ref}}$ (m/s) & 15 & 15 \\
    Alignment floor, $g_{\min}$ & 0.8 & 0.7 \\
    Lane scale, $\sigma_d$ (m) & 0.45 & 0.45 \\
    Heading scale, $\sigma_\psi$ (rad) & 0.12 & 0.12 \\
    Acceleration scale, $a_{\mathrm{scale}}$ (m/s$^2$) & 5 & 4 \\
    Steering scale, $\delta_{\mathrm{scale}}$ (rad) & 0.5 & 0.5 \\
    Lower ramp speed, $v_{\mathrm{low}}$ (m/s) & 1.5 & 1.5 \\
    Upper ramp speed, $v_{\mathrm{high}}$ (m/s) & 3.0 & 3.0 \\
    \hline
  \end{tabular}
\end{table}
\subsection{Ensemble Constants}

Table~\ref{tab:appendix-ensemble-constants-v3} lists the default constants used to evaluate and combine the plans from individual members of the ensemble policy. These are different from the values used in the training reward parameters. The progress weights $\lambda_a$ and $\lambda_\delta$, and the temperature $T_{\mathrm e}$, are used as in \eqref{eq:ensemble-weights-v3}. However, the blending weights are not fixed and are computed at each decision step based on the plans output by the individual members.

\begin{table}[!ht]
  \centering
  \caption{Default constants for ensemble assessment and blending.}
  \label{tab:appendix-ensemble-constants-v3}
  \footnotesize
  \setlength{\tabcolsep}{4pt}
  \renewcommand{\arraystretch}{1.15}
  \begin{tabular}{@{}lr@{}}
    \hline
    Constant & Value \\
    \hline
    Softmax temperature, $T_{\mathrm e}$ & 1.0 \\
    Acceleration progress weight, $\lambda_a$ & 0.2 \\
    Steering progress weight, $\lambda_\delta$ & 0.05 \\
    Obstacle-clearance weight & 2.0 \\
    Predicted-contact weight & 4.0 \\
    Road-boundary clearance weight & 2.0 \\
    Obstacle assessment horizon (s) & 2.0 \\
    Base obstacle margin (m) & 0.1 \\
    Obstacle-clearance cap (m) & 2.0 \\
    Desired road-boundary margin (m) & 0.5 \\
    Lateral comparison time (s) & 1.0 \\
    Grouping separation threshold (m) & 1.75 \\
    \hline
  \end{tabular}
\end{table}
\FloatBarrier
\section{Network Sizes}
\label{app:network-sizes-v3}

This appendix gives the inputs, outputs, and sizes of the learned networks,
which Table~\ref{tab:appendix-network-sizes-v3} summarizes. We use a latent
dimension of $d_z=16$, a context dimension of $d_c=128$, a planning horizon of
$H=60$ steps, and up to ten actors. All networks are multilayer perceptrons with SiLU hidden activations and linear output layers. The actor
and corridor encoders apply shared weights to each actor or corridor sample,
and the mean and maximum of their outputs are concatenated. Their size
therefore does not depend on the number of actors or corridor samples. In
Table~\ref{tab:appendix-network-sizes-v3}, pool marks this pooling, and tanh
marks the outputs bounded by a hyperbolic tangent.

\subsection{Nominal Networks}

\noindent\textbf{Context encoder $E_\eta$.}
Its actor encoder maps nine features per actor to 64 values: presence, relative
position, velocity, the sine and cosine of the heading, width, and length.
Pooling gives 128 values. Its trunk adds five ego features, four corridor
features, and the previous control input
$\mathbf u_{\mathrm{prev}}$ (acceleration and steering), for 139 inputs, and outputs $\mathbf c$.

\noindent\textbf{Posterior encoder $Q_\kappa$.}
As in \eqref{eq:il-cvae-posterior-v3}, it reads $\mathbf c$, the expert
controls $\mathbf u^\star$ (two features per step), and the expert states
$\mathbf x^\star$ (encoded as five features per step), for 548 inputs. Its 32 outputs give $\mathbf m$ and
the logarithm of $\mathbf s$. It is used only during training.

\noindent\textbf{Trajectory decoder $D_\omega$.}
It maps $(\widetilde{\mathbf z},\mathbf c)$, with 144 inputs, to the 120 values
of $\mathbf u^0$, which a hyperbolic tangent bounds to the control limits.

\noindent\textbf{Nominal cost model $C_\beta$.}
It maps $\mathbf c$ to the 12 logits $(\mathbf q_w,\mathbf q_\theta)$ of
Appendix~\ref{app:cem-costs-v3}, which give
$(\mathbf w^0,\boldsymbol\theta^0)$.

\subsection{Residual Networks}

The plan generator $G_\gamma$ adds $\mathcal R_{z,\boldsymbol\phi_z}$ and
$\mathcal R_{u,\boldsymbol\phi_u}$ to $D_\omega$, and the cost parameter map
$A_\rho$ adds $\mathcal R_{\mathrm{cost},\boldsymbol\phi_c}$ to $C_\beta$. The
final layers of the three residuals are initialized to zero, so RL starts from
the nominal policy.

The latent and cost residuals read $\mathcal O$ as four ego values, seven
values per actor, the bounds $y_{\min}$ and $y_{\max}$, and seven features per
sample of the corridor bounds ahead of the ego vehicle. These features are the
sample distance, the two bounds, the corridor width and center, and the change
of each bound from its value at the ego position.

\noindent\textbf{Latent residual $\mathcal R_{z,\boldsymbol\phi_z}$.}
This network runs for every candidate plan. Its head receives the ego values,
the bounds, 16 pooled corridor values, 32 pooled actor values, $\mathbf z$, and
$\mathbf c$, for 198 inputs. Its 16 outputs are added to $\mathbf z$ to give
$\widetilde{\mathbf z}$. It has 7,432 parameters.

\noindent\textbf{Control residual $\mathcal R_{u,\boldsymbol\phi_u}$.}
This network runs for every candidate plan and for the final plan. Its encoder compresses
$\mathbf u^0$ to eight values. Its head receives these values,
$\widetilde{\mathbf z}$, and $\mathbf c$, for 152 inputs. Its 120 outputs form
$\Delta\mathbf u$, whose magnitude is bounded componentwise by
$\mathbf b^{\mathrm{res}}$ using scaled hyperbolic tangents. The scale $s_u$ in
\eqref{eq:full-generator-v3} defaults to 0.25. The rollout uses the sum
$\mathbf u^0+s_u\Delta\mathbf u$ directly, giving the effective bound in
\eqref{eq:constraints-v3}. This network has 9,896 parameters.

\noindent\textbf{Cost residual $\mathcal R_{\mathrm{cost},\boldsymbol\phi_c}$.}
This network runs once per planning decision. Its head has the same inputs as
the latent residual head except $\mathbf z$, for 182 inputs. Its 12 outputs are
$(\mathbf r_w,\mathbf r_\theta)$. It has 6,788 parameters.

\subsection{Totals}

ARS searches over the 24,116 entries of $\boldsymbol\phi$ in
\eqref{eq:rl-parameters-v3}, while the 453,444 parameters of $E_\eta$,
$D_\omega$, and $C_\beta$ stay frozen. Because $Q_\kappa$ is used only during
training, one deployed member has 477,560 parameters. The three-member
Longest6 v2 ensemble loads a full policy per member, for 1,432,680 stored
parameters including the repeated nominal weights.

\begin{table}[!ht]
  \centering
  \caption{Network layers and parameter counts. Layer widths give the input
  size, hidden width $\times$ depth, and output size.}
  \label{tab:appendix-network-sizes-v3}
  \footnotesize
  \setlength{\tabcolsep}{3pt}
  \renewcommand{\arraystretch}{1.15}
  \begin{tabular}{@{}llllr@{}}
    \hline
    Network & Component & Layer type & Layer widths & Params. \\
    \hline
    $E_\eta$ & Actor enc. & Dense + pool & 9--$256{\times}1$--64 & 19,008 \\
      & Trunk & Dense & 139--$256{\times}3$--128 & 200,320 \\
    $Q_\kappa$ & Full network & Dense & 548--$256{\times}3$--32 & 280,352 \\
    $D_\omega$ & Full network & Dense + tanh
      & 144--$256{\times}3$--120 & 199,544 \\
    $C_\beta$ & Full network & Dense & 128--$128{\times}2$--12 & 34,572 \\
    \hline
    Nominal total & & & & 733,796 \\
    \hline
    $\mathcal R_{z,\boldsymbol\phi_z}$ & Actor enc. & Dense + pool
      & 7--$16{\times}1$--16 & 400 \\
      & Corridor enc. & Dense + pool & 7--$8{\times}1$--8 & 136 \\
      & Head & Dense & 198--$32{\times}1$--16 & 6,896 \\
    $\mathcal R_{u,\boldsymbol\phi_u}$ & Control enc. & Dense
      & 120--$8{\times}1$--8 & 1,040 \\
      & Head & Dense + tanh & 152--$32{\times}1$--120 & 8,856 \\
    $\mathcal R_{\mathrm{cost},\boldsymbol\phi_c}$ & Actor enc. & Dense + pool
      & 7--$16{\times}1$--16 & 400 \\
      & Corridor enc. & Dense + pool & 7--$8{\times}1$--8 & 136 \\
      & Head & Dense & 182--$32{\times}1$--12 & 6,252 \\
    \hline
    Residual total & & & & 24,116 \\
    \hline
  \end{tabular}
\end{table}
\section{Training Hyperparameters}
\label{app:training-hparams-v3}

Table~\ref{tab:training-hparams} lists the hyperparameters of the two 
stages of IL and RL fine-tuning described in Section~\ref{sec:training-details}.

For each policy, we selected the checkpoint with the highest mean training
return. The Longest6 v2
ensemble used the Conservative policy in 69 {,}276 ARS iterations
(about 39 hours, estimated from checkpoint save times) and two other
variants in 104 {,}646 and 125{,}584 iterations (about 77 hours of recorded
ARS training for the latter). The individually evaluated Aggressive
checkpoint was saved at iteration 39{,}737 of its recorded ARS run, after
approximately 17 hours.

\begin{table}[!ht]
  \centering
  \caption{Training hyperparameters.}
  \label{tab:training-hparams}
  \footnotesize
  \setlength{\tabcolsep}{4pt}
  \renewcommand{\arraystretch}{1.12}
  \begin{tabular}{@{}lr@{}}
    \hline
    Hyperparameter & Value \\
    \hline
    \multicolumn{2}{@{}l}{\emph{Stage 1 (CVAE)}} \\
    Steps / batch size & 5{,}000 / 1{,}024 \\
    Learning rate & $3\times10^{-4}$ \\
    $\lambda_{\mathrm{KL}}$ / smoothness weight & $10^{-3}$ / $10^{-3}$ \\
    \hline
    \multicolumn{2}{@{}l}{\emph{Stage 2 (cost learning through CEM)}} \\
    CEM samples $N$ / iterations $K$ & 64 / 5 \\
    Softmax temperature & $10\rightarrow1$ \\
    State / control matching weight & 1 / 0.2 \\
    $\lambda_{\mathrm{lane}}$ / $\lambda_{\mathrm{coll}}$ & 50 / 50 \\
    Cost-only step: steps / batch / LR & 1{,}000 / 1{,}024 / $10^{-4}$ \\
    \hline
    \multicolumn{2}{@{}l}{\emph{RL (ARS)}} \\
    Directions $n_{\mathrm d}$ / top directions $b$ & 256 / 25 \\
    Perturbation scale $\nu$ & 0.1 \\
    Step size $\alpha_{\mathrm{ARS}}$ (cosine) & $0.02\rightarrow0.005$ \\
    Episode length & 500 steps (50~s) \\
    Penalty curriculum & $4\%\rightarrow100\%$ over 4{,}000 it. \\
    Held-out evaluation & every 25 it., $9\times4$ episodes \\
    Trainable parameters & 24{,}116 \\
    \hline
  \end{tabular}
\end{table}

\section*{Use of Generative AI}
The authors used generative AI (Astra and Opus) to proofread and refine
the prose and create the pipeline diagrams. They reviewed and revised
the text.

\bibliographystyle{IEEEtran}
\renewcommand{\IEEEbibitemsep}{0pt plus .5pt minus 1.2pt}
\bibliography{references}

\end{document}